\documentclass[opendfm]{xlance/xlance}

\usepackage{booktabs}
\usepackage{multirow}
\usepackage{array}
\usepackage{float}
\usepackage{tabularx}
\usepackage{ragged2e}
\usepackage[table]{xcolor}
\usepackage{amsmath,amssymb}
\usepackage{graphicx}
\usepackage[nameinlink,noabbrev]{cleveref}

\definecolor{placeholderRed}{HTML}{8B1E1E}

\newcolumntype{Y}{>{\RaggedRight\arraybackslash}X}
\newcolumntype{C}[1]{>{\Centering\hyphenpenalty=10000\exhyphenpenalty=10000\arraybackslash}p{#1}}
\newcolumntype{L}[1]{>{\RaggedRight\hyphenpenalty=10000\exhyphenpenalty=10000\arraybackslash}p{#1}}

\newcommand{\reporttitle}{CatPaw: an agentic system for computational catalysis through graph engineering}
\title{\reporttitle}

\small{
\author[1]{\equalcontribution{Situo Zhang}}
\author[1,3,4]{\equalcontribution{Xuanze Lin}}
\author[1,2,5,7]{\correspondence{chenlusz@sjtu.edu.cn}{Lu Chen}}
\author[3]{Xianyang Zhang}
\author[1]{Zichen Zhu}
\author[1,5]{Hanqi Li}
\author[5]{Bo Chen}
\author[3]{Xueqing Gong}
\author[6]{Yuqiang Li}
\author[5]{Xin Chen}
\author[1,5,7]{Kai Yu}
}

\renewcommand\affiliation[2][]{\addtolist[#1]{#2}{\affiliationlist}{\affiliationformat}{\par}}
\small{
\affiliation[1]{X-LANCE Lab, School of Computer Science, Shanghai Jiao Tong University, Shanghai, China}
\affiliation[2]{Shanghai Innovation Institute, Shanghai, China}
\affiliation[3]{School of Chemistry and Chemical Engineering, Shanghai Jiao Tong University, Shanghai, China}
\affiliation[4]{Zhiyuan College, Shanghai Jiao Tong University, Shanghai, China}
\affiliation[5]{Suzhou Laboratory, Suzhou, China}
\affiliation[6]{Shanghai Artificial Intelligence Laboratory, Shanghai, China}
\affiliation[7]{Jiangsu Key Lab of Language Computing, Suzhou, China}
}
\abstract{
Catalysis research increasingly employs density functional theory to uncover atomistic mechanisms and accelerate catalyst discovery, yet translating scientific questions into reliable computational studies still requires substantial expertise and manual coordination. Here we introduce \textsc{CatPaw}, an autonomous multi-agent system for end-to-end computational studies in catalysis. \textsc{CatPaw} integrates 30 scientific and computational tools that support structure modeling, first-principles computation, validation, and analysis. Its hierarchical architecture organizes each study as an executable directed acyclic graph, coordinates dependent calculations through staged validation, and distills prior outcomes, failures, and recovery strategies into reusable memory. To evaluate these capabilities, we introduce \textsc{CatBench}, an expert-curated benchmark comprising 72 tasks spanning structural optimization, electronic characterization, and reaction modeling. Evaluation on \textsc{CatBench} demonstrates that \textsc{CatPaw} consistently outperforms existing agent frameworks across diverse computational tasks in scientific accuracy and task completion. Two case studies in heterogeneous catalysis further assess \textsc{CatPaw}'s ability to address scientific questions concerning defect-induced electron localization and surface reaction mechanisms. Together, these capabilities establish \textsc{CatPaw} as a practical agentic infrastructure for augmenting chemists and accelerating reliable catalyst discovery.
}

\metadatainfo{
    \small\makebox[\linewidth][c]{
        \href{https://github.com/OpenDFM/CatPaw-public}{\github~\textbf{Code}}
    }
}

\begin{document}
\publishdate{\today}
\maketitle
\fancyhead[L]{}
\fancyhead[C]{\nouppercase{\reporttitle}}

\tableofcontents

\section{Introduction}

Catalysis is foundational to a broad range of technologies spanning chemical manufacturing, environmental remediation, and energy conversion~\cite{mitchell2021nanoscale,osman2023biofuel,mitchell2024transcending}. Across these applications, catalytic performance is influenced by coupled atomic-scale factors, including surface structure, intermediate binding, charge distribution, and reaction mechanisms, which are difficult to capture through intuition or trial-and-error experiments. Density functional theory (DFT) has therefore become central to catalyst research, offering a \textit{first-principles} route to atomic-scale insights and quantitative descriptors that are hard to access experimentally~\cite{norskov2009towards,studt2011density}. By linking atomic structure to catalytic activity and selectivity, DFT-based computational chemistry methods provide a foundation for rational catalyst design.

\begin{figure}[!tp]
\centering
\includegraphics[width=\linewidth]{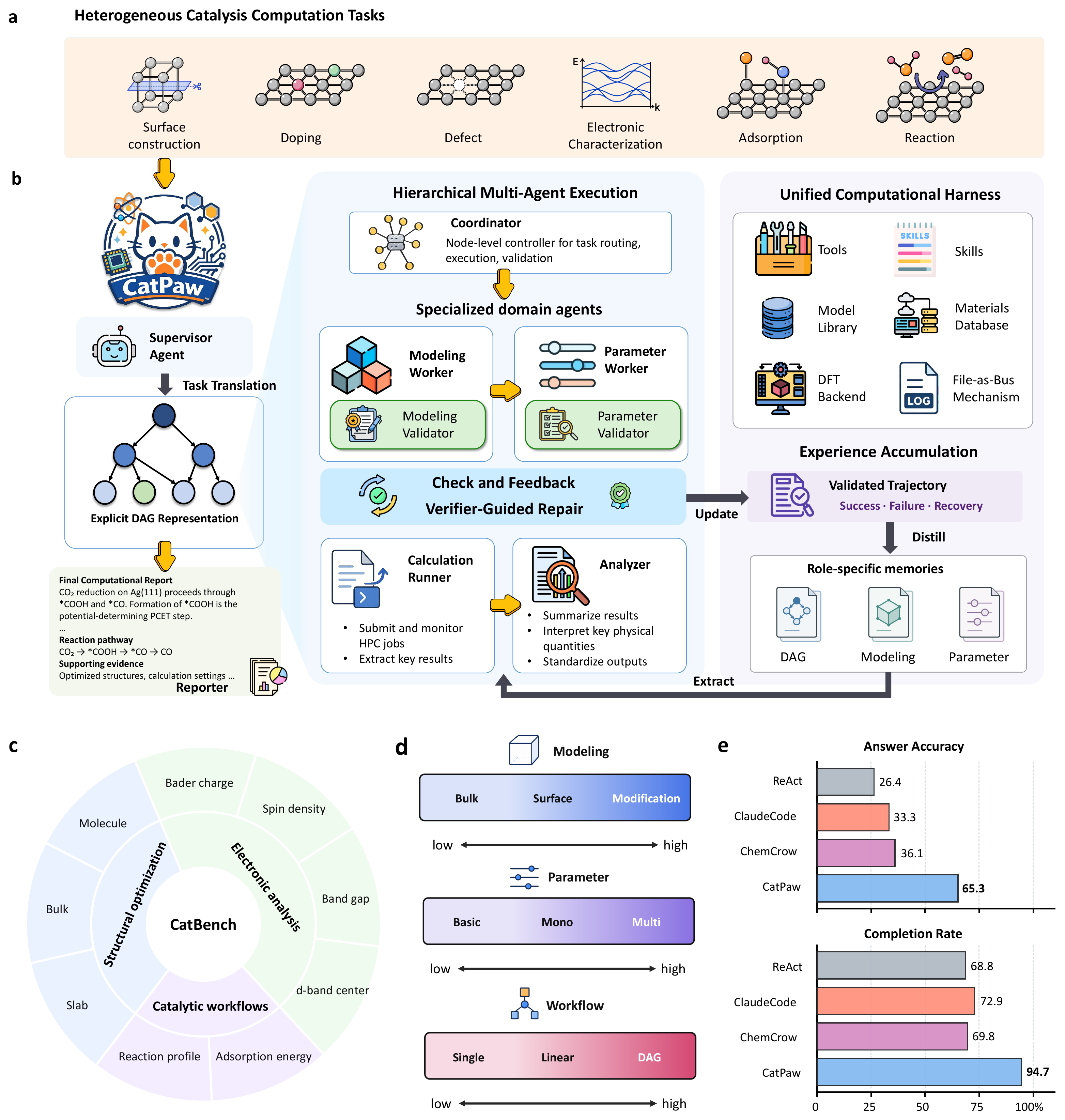}
\caption{Overview of \textsc{CatPaw} and \textsc{CatBench}. \textbf{a}, Representative computational tasks in catalysis. \textbf{b}, Hierarchical multi-agent architecture: a Supervisor plans an executable DAG, while node-level Coordinators route tasks through specialized agents for modeling, parameterization, validation, computation, and analysis. \textbf{c}, Nine task categories in \textsc{CatBench}, grouped into structural optimization, electronic analysis, and catalytic workflows. \textbf{d}, Three dimensions of task difficulty: modeling, parameterization, and workflow complexity. \textbf{e}, Answer accuracy and completion rate of \textsc{CatPaw} and three agentic baselines across the 72 benchmark tasks.}
\label{fig:overview}
\end{figure}

In practice, however, computational catalysis still demands substantial expert judgment and manual coordination. A typical study requires researchers to construct physically sound models, identify representative intermediate configurations, propose plausible reaction pathways, choose appropriate computational parameters, and select suitable analysis methods (\Cref{fig:overview}.a)~\cite{butera2024density,deshpande2020graph}. Moreover, comparing energies across multiple structures requires researchers to maintain a consistent modeling basis, well-defined references, and comparable numerical accuracy throughout the study. These coupled decisions make computational catalysis highly dependent on expertise and difficult to scale across new catalyst systems and reaction studies~\cite{butera2024density,grajciar2018towards,steiner2022autonomous}.

Recent progress in large language model (LLM)-based agents~\cite{gpt4,gpt5,guo2025deepseekr1,glm5} has opened a new route for automating complex scientific workflows. Across scientific domains, agents including CRISPR-GPT~\cite{qu2026crispr}, Biomni~\cite{biomni}, and SciToolAgent~\cite{ding2025scitoolagent} have extended LLM--tool integration to gene editing, biomedicine, and general scientific tool use. In chemistry, pioneering systems such as Coscientist~\cite{boiko2023autonomous} and ChemCrow~\cite{bran2024augmenting} have integrated language models with tools for literature search, synthesis planning, and laboratory automation to support multi-step research tasks. More recently, LLM-based agents have been developed for first-principles computational research. Emerging frameworks encode expert knowledge to support key stages of DFT studies, including structure modeling, computational parameter setup, and job execution on high-performance computing platforms~\cite{xia2025agentic,wang2025dreams,liu2025vaspilot,hu2026tritondft}. Collectively, these efforts demonstrate the potential of LLM-driven agents to translate computational research objectives into executable DFT workflows.

Despite this progress, autonomous computational catalysis still faces several critical challenges. (i) \textbf{Long-horizon execution:} catalyst studies comprise chains of \textit{interdependent calculations} in which structural models, operating conditions, and intermediate states must remain physically consistent across stages. As trajectories lengthen, LLM agents become increasingly susceptible to context drift and compounding errors~\cite{sinha2026illusion}, making such consistency difficult to maintain. (ii) \textbf{Scientific validity:} catalyst modeling and parameter selection require chemically well-founded decisions, yet LLM agents can generate plausible but unjustified choices. Reliable autonomy therefore requires fine-grained validation of modeling methods and computational settings. (iii) \textbf{Experience accumulation:} as agents conduct more studies, valuable experience continuously accumulates across computational workflows. Yet they lack a principled mechanism to distill such experience into reusable knowledge that can guide subsequent studies, resulting in repeated exploration rather than cumulative improvement. Addressing these challenges requires an agentic architecture capable of coherent long-horizon execution, domain-grounded validation, and continual learning across computational studies.

Here we present \textsc{CatPaw}, an autonomous agentic framework for first-principles calculations in catalysis (\Cref{fig:overview}.b). In catalyst studies, subsequent calculations often rely on structures and results from earlier steps. To represent these dependencies explicitly, \textsc{CatPaw} organizes each study as an executable \textit{directed acyclic graph} (DAG), with individual nodes corresponding to distinct stages of catalyst modeling and DFT calculation. A hierarchical multi-agent architecture coordinates graph execution with specialized agents and 30 tools for modeling, parameterization, computation, validation, and analysis. This graph-based formulation breaks long-horizon studies into local computations while preserving explicit dependencies across the workflow. Global state is maintained through persistent workspace files using a \textit{file-as-bus} mechanism~\cite{chen2026longhorizon}, allowing agents to share  models, parameters and results across nodes. To assess scientific validity, modeling and parameterization are coupled with fine-grained worker--validator loops. These loops assess the physical soundness of models and parameters, guide revisions when needed, and incorporate \textit{human-in-the-loop} review for uncertain cases.  Additionally, \textsc{CatPaw} maintains dedicated role-specific memories that distill validated outcomes, corrective experience, and reusable computational knowledge. Together, these mechanisms support coherent long-horizon execution, domain-grounded validation, and continual improvement across computational workflows in catalysis.

To evaluate autonomous agents on computational research tasks in catalysis, we introduce \textsc{CatBench}, an expert-curated benchmark drawn mainly from the literature, featuring representative tasks in heterogeneous catalysis (\Cref{fig:overview}.c). Each task is formulated as a detailed natural-language instruction that specifies the catalytic system, computational objective, relevant physical constraints, and target outputs. \textsc{CatBench} requires agents to translate these instructions into end-to-end computational workflows. These 72 tasks cover nine categories, with difficulty characterized along three complementary dimensions (\Cref{fig:overview}.d): modeling, parameterization, and workflow complexity.

Evaluation on \textsc{CatBench} shows that \textsc{CatPaw} achieves 65.3\% answer accuracy and a 94.7\% completion rate (\Cref{fig:overview}.e), substantially outperforming the three agentic baselines on both metrics. Its advantages are most pronounced on complex, dependency-rich workflows, where \textsc{CatPaw} also exhibits stronger consistency in modeling and parameterization. Case studies further demonstrate its ability to coordinate calculations of surface-defect electronic structure and multistep reaction thermodynamics, recovering key findings from published studies. These results support \textsc{CatPaw} as a framework for end-to-end computational studies in catalysis, helping researchers investigate catalytic mechanisms and providing a basis for catalyst-discovery workflows.

\section{Results}

\subsection{\textsc{CatPaw} system architecture}

\textsc{CatPaw} is an LLM-powered agentic framework for autonomous first-principles calculations in catalysis. Given a research objective expressed in natural language, it plans and executes the calculations needed to address that objective. Its design is motivated by a central observation: computational studies in catalysis involve interdependent DFT calculations. \textsc{CatPaw} therefore represents each study as an executable \textit{directed acyclic graph}(DAG). Each node corresponds to a physically meaningful computational task, while each edge encodes a prerequisite relationship.

\textsc{CatPaw} executes the task graph through a hierarchical multi-agent architecture. At the global level, a \textit{Supervisor} translates the research objective into a DAG of calculation stages and can extend the graph during execution. Each node is assigned to a \textit{Coordinator}, which routes it through specialized agents for structure modeling, model validation, input preparation, parameter validation, calculation execution, and result analysis. The \textit{Coordinator} manages the progression between these phases, while domain-specific decisions are made by the corresponding specialized agents.

The agents operate within a unified computational harness~\cite{lopopolo2026harnessengineering} comprising 30 tools together with 9 role-scoped skills~\cite{zhang2025agentskills}. The Vienna Ab initio Simulation Package (VASP)~\cite{kresse1996efficiency, kresse1996iterative, kresse1999paw} serves as the primary first-principles backend. External databases and local resources, including the Materials Project~\cite{horton2025accelerated} and pseudopotential libraries, provide the structures and computational data required during execution. The agents select and combine these resources to carry out the computational tasks assigned to each DAG node.

To ensure scientific validity, \textsc{CatPaw} validates critical modeling and parameter choices before launching DFT calculations. Structure modeling and parameterization are each organized as a worker--validator loop. A proposed structure or input configuration proceeds only after its chemical and methodological consistency has been verified. Otherwise, it is returned to the corresponding worker for revision. \textsc{CatPaw} also supports a \textit{human-in-the-loop} mode. An expert can inspect validated structures and parameters, provide feedback, and guide the agents toward appropriate revisions before execution continues.

Each run produces persistent artifacts, including atomic structures, input parameters, validation decisions, calculation outputs, and analysis results. These artifacts are stored in a unified workspace, forming a \textit{file-as-bus} mechanism that maintains the state of the DAG and transfers information across agents and dependent stages. They also preserve explicit and inspectable evidence for downstream decisions. Beyond its core execution framework, \textsc{CatPaw} supports optional role-specific memories for experience reuse. These memories distill validated outcomes, failure diagnoses, and corrective trajectories into three dedicated banks. The \textit{Supervisor memory} stores task-decomposition strategies, while the \textit{modeling} and \textit{parameter memories} store reusable experience in structure construction and parameter selection. Relevant memories are retrieved in subsequent studies to guide planning, execution, and failure recovery. Together, these capabilities enable \textsc{CatPaw} to reliably coordinate and execute long-horizon computational workflows in catalysis.

Appendix~\ref{app:framework} describes the agent roles, tools, and skills (\Crefrange{tab:appendix-agents}{tab:appendix-skills}). \Crefrange{fig:si-interface-workflow}{fig:si-interface-monitor} illustrate the user interface.

\subsection{\textsc{CatBench}}
To quantitatively evaluate autonomous agents in computational catalysis, we introduce \textsc{CatBench}, a benchmark designed to reflect real-world research practice, with representative tasks in heterogeneous catalysis. Each task is formulated as a natural-language research instruction grounded in materials drawn from public databases and the published literature. Agents must autonomously complete the requested computational study and report the target physical quantities, such as energies, charge distributions, and densities of states.

The benchmark systematically characterizes task difficulty along three dimensions: \textbf{modeling complexity (M1--M3)}, \textbf{parameterization complexity (P1--P3)}, and \textbf{workflow complexity (W1--W3)}. Modeling complexity reflects the difficulty of preparing the required structures, ranging from directly usable structures, through surface construction, to structural modifications such as adsorption, doping, and defect engineering. Parameterization complexity reflects the sophistication of the computational setup, progressing from standard settings, to the introduction of a single correction, and ultimately to the coordinated use of multiple correction schemes. Workflow complexity captures the dependency structure of the computation, ranging from a single calculation, through sequential pipelines, to graph-structured workflows. Detailed definitions of the individual levels within each dimension are provided in Appendix~\ref{app:catbench}.

\textsc{CatBench} comprises nine representative categories and 72 computational tasks: molecular optimization, bulk optimization, surface optimization, Bader charge analysis, spin localization, band-gap calculation, d-band center analysis, adsorption-energy evaluation, and reaction-profile construction. Difficulty labels and detailed descriptions for individual tasks are provided in Appendix~\ref{app:catbench-tasks}.

\subsubsection{Evaluation metrics}

We define four complementary evaluation metrics for \textsc{CatBench}: (i) \textbf{Answer Accuracy}, which measures the agreement between agent-produced numerical results and expert-validated reference values within predefined tolerances, thereby capturing end-to-end task correctness; (ii) \textbf{Completion Rate}, which measures the proportion of required calculations that are successfully completed and produce the required outputs, capturing progress across the task graph; (iii) \textbf{Modeling Accuracy}, which evaluates the agreement between agent-generated structures and expert-specified modeling targets, together with their physical validity; and (iv) \textbf{Parameter Accuracy}, which evaluates the consistency of key computational settings with expert-validated choices and the physical requirements of the target system.

We compare \textsc{CatPaw} against three representative LLM-based agent approaches: ReAct~\cite{yao2023react}, Claude Code~\cite{claudecode}, and ChemCrow~\cite{bran2024augmenting}. All four harnesses have access to the same specialized tools and skills developed for \textsc{CatPaw}. ReAct interleaves reasoning with tool actions and observations; Claude Code is a widely used agent harness whose code execution environment supports computational chemistry workflows; and ChemCrow integrates chemistry-oriented reasoning with the planning and execution of multistep chemical tasks. We selected MiniMax-M2.7~\cite{minimax2026m2} to balance model capability and evaluation cost, using the same LLM across all four harnesses for a controlled comparison. All evaluations use the same \textsc{CatBench} task instructions and acceptance criteria.

\subsubsection{Evaluation results on CatBench}

\begin{figure}[t]
\centering
\includegraphics[width=\linewidth]{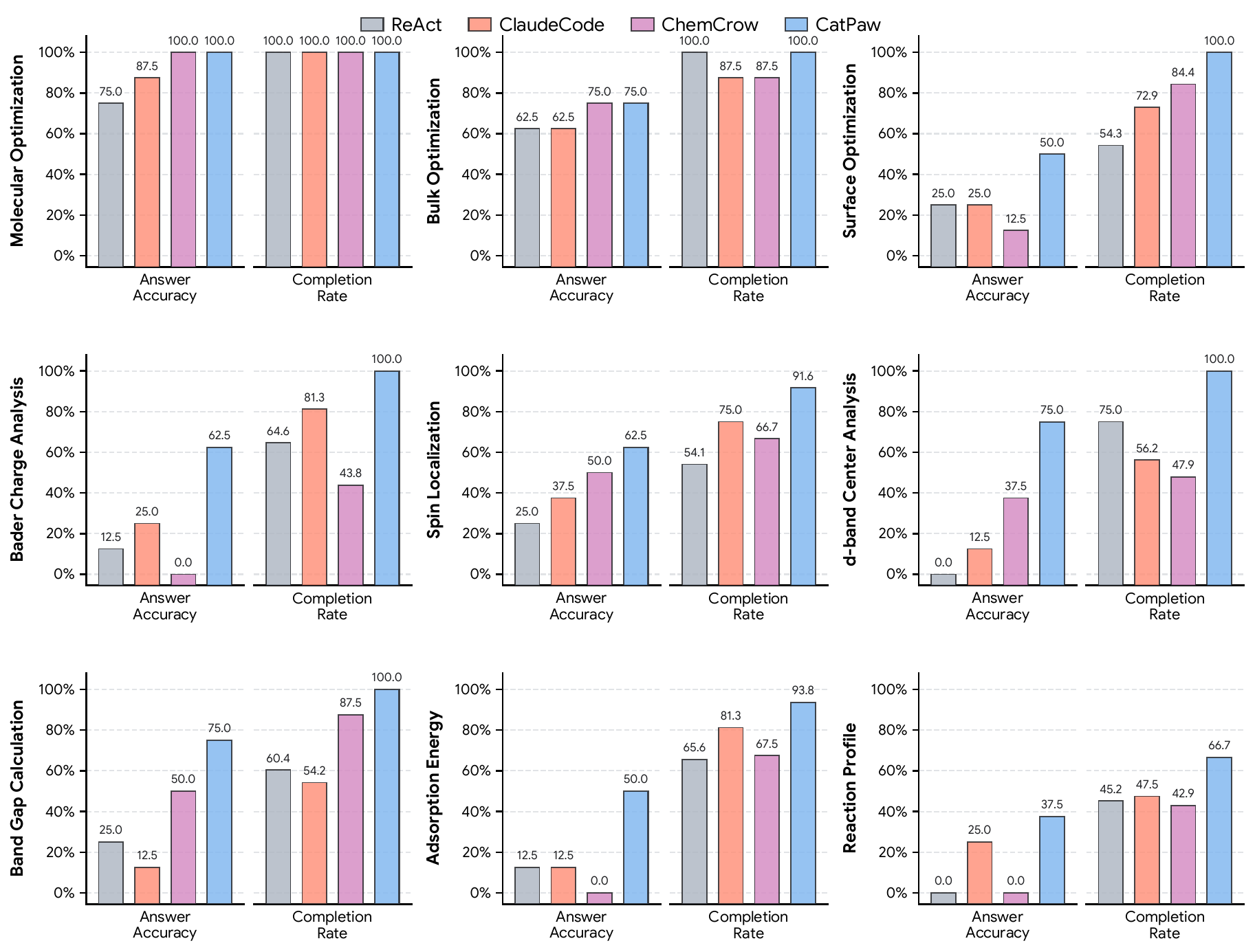}
\caption{Main \textsc{CatBench} results across nine first-principles catalysis task categories. Each panel reports answer accuracy and completion rate for ReAct, Claude Code, ChemCrow, and \textsc{CatPaw}.}
\label{fig:main-results}
\end{figure}

\paragraph{\textsc{CatPaw} substantially improves overall performance on \textsc{CatBench}.}
To assess the overall performance of \textsc{CatPaw}, we evaluate all methods across the nine task categories in \textsc{CatBench} and report their answer accuracy and completion rate (\Cref{fig:overview}.e). \textsc{CatPaw} achieves an average answer accuracy of 65.3\%, substantially outperforming ReAct (26.4\%), Claude Code (33.3\%), and ChemCrow (36.1\%). \textsc{CatPaw} also reaches a completion rate of 94.7\%, compared with ReAct (68.8\%), Claude Code (72.9\%), and ChemCrow (69.8\%). These results demonstrate clear improvements in both end-to-end task correctness and workflow completion.

\paragraph{\textsc{CatPaw} delivers the largest gains on long-horizon catalytic workflows.}
\Cref{fig:main-results} presents the category-level results, with particularly large gains on d-band center analysis, adsorption-energy evaluation, and reaction-profile construction. On d-band center analysis, \textsc{CatPaw} achieves 75.0\% answer accuracy, substantially outperforming ReAct (0.0\%), Claude Code (12.5\%), and ChemCrow (37.5\%), while reaching 100.0\% completion compared with 75.0\%, 56.2\%, and 47.9\%, respectively. Similar trends are observed for adsorption-energy evaluation, where \textsc{CatPaw} reaches 50.0\% answer accuracy versus 12.5\% for ReAct and Claude Code and 0.0\% for ChemCrow. For reaction-profile construction, \textsc{CatPaw} achieves 37.5\% answer accuracy, compared with 25.0\% for Claude Code, while both ReAct and ChemCrow fail to solve any task correctly (0.0\%). These tasks require multiple dependent calculations to be coordinated across extended execution trajectories, underscoring long-horizon dependency management as a key challenge for autonomous computational catalysis.

\begin{figure}[t]
\centering
\includegraphics[width=0.7\linewidth]{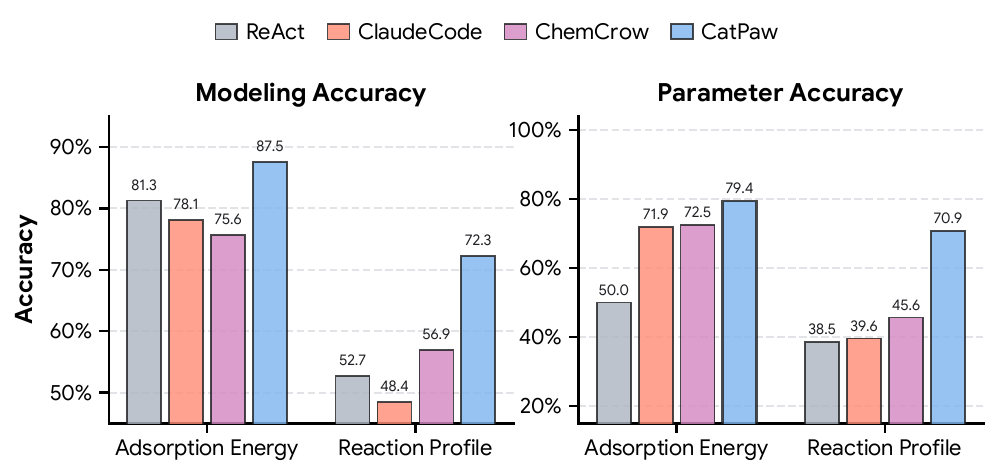}
\caption{Modeling and parameter accuracy on adsorption-energy and reaction-profile tasks.}
\label{fig:adsorption-reaction-accuracy}
\end{figure}

\paragraph{Consistent modeling and parameterization are critical for complex surface chemistry.}
Having identified long-horizon workflows as a major source of difficulty, we next examine modeling and parameter accuracy on adsorption-energy and reaction-profile tasks (\Cref{fig:adsorption-reaction-accuracy}). For adsorption-energy evaluation, \textsc{CatPaw} reaches 87.5\% modeling accuracy and 79.4\% parameter accuracy, exceeding the best-performing baseline on each metric by 6.2 and 6.9 percentage points respectively. The gap becomes substantially larger for reaction-profile construction, where \textsc{CatPaw} achieves 72.3\% modeling accuracy and 70.9\% parameter accuracy, compared with 56.9\% and 45.6\% for the strongest baselines. The larger gap on reaction-profile tasks indicates that maintaining consistent structural models and computational settings becomes increasingly important as multiple intermediates and reference calculations must be coordinated within a single workflow.

\begin{figure}[t]
\centering
\includegraphics[width=\linewidth]{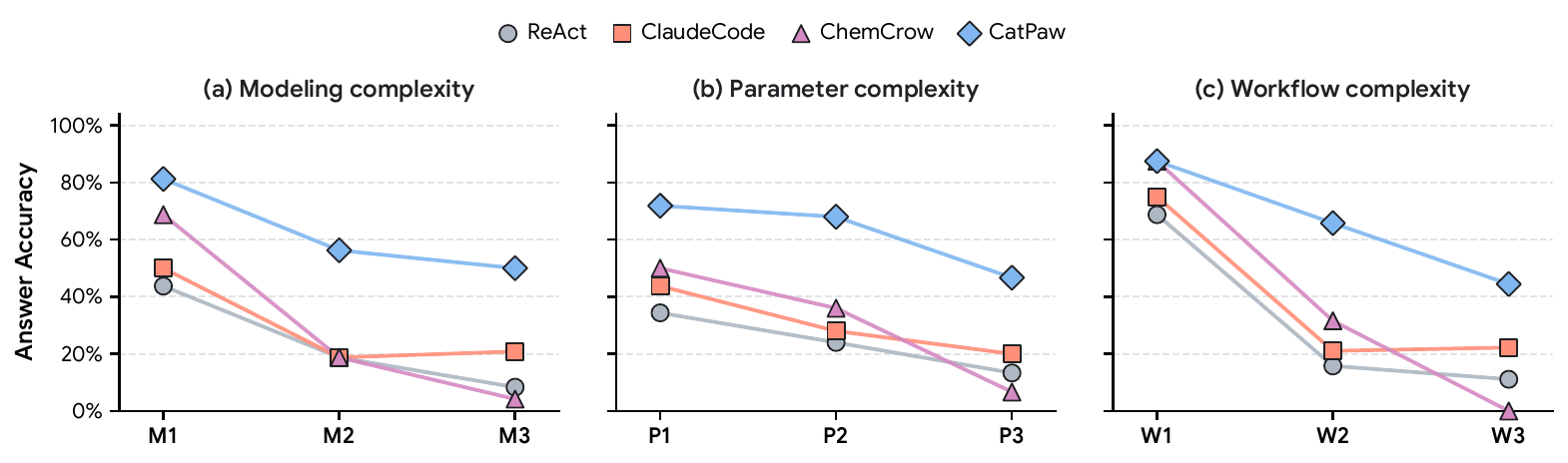}
\caption{Difficulty-stratified benchmark results for \textbf{a}, modeling complexity; \textbf{b}, parameterization complexity; and \textbf{c}, workflow complexity. Each panel reports answer accuracy within the corresponding difficulty group.}
\label{fig:difficulty-stratified}
\end{figure}

\paragraph{\textsc{CatPaw} maintains its advantage across increasing task complexity.}
Finally, we stratify answer accuracy by the three \textsc{CatBench} difficulty dimensions: modeling, parameterization, and workflow complexity (\Cref{fig:difficulty-stratified}). Accuracy generally decreases as task complexity increases, while \textsc{CatPaw} achieves the highest or joint-highest accuracy in every difficulty group. At the highest modeling-complexity level (M3; \Cref{fig:difficulty-stratified}.a), \textsc{CatPaw} achieves 50.0\% answer accuracy, compared with 20.8\% for the strongest baseline; at the highest workflow-complexity level (W3; \Cref{fig:difficulty-stratified}.c), it achieves 44.4\%, compared with 22.2\%. These results show that its performance advantage persists on tasks requiring complex structural modeling and graph-structured workflows.

\paragraph{Validation improves answer accuracy and task completion.}
Across all 72 \textsc{CatBench} tasks, disabling both the modeling and parameter validators reduces answer accuracy from 65.3\% to 48.6\% and completion rate from 94.7\% to 86.6\%. Parameter accuracy decreases by 9.0 percentage points and modeling accuracy by 1.3 percentage points.

\subsubsection{Memory self-evolution on reaction-profile workflows}

To improve performance through accumulated experience, \textsc{CatPaw} distills validated execution trajectories into three role-specific memory banks that guide subsequent tasks. The \emph{DAG memory} captures experience in task decomposition, graph extension, dependency management, and failure recovery. The \emph{modeling memory} records structure-construction decisions, including adsorption-site selection, intermediate placement, and surface constraints. The \emph{parameter memory} stores computational settings and recovery strategies, such as spin treatment, DFT+U corrections, k-point sampling, and convergence repair. The Supervisor, modeling agents, and parameter agents retrieve experience from their corresponding memory banks to inform decisions during task execution.

Reaction Profile tasks provide a demanding test of all three memory types because they require coherent workflows, compatible structures, and consistent parameters across dependent calculations. We populate the three memory banks with validated trajectories from 38 distinct warm-up tasks. Each task involves a single calculation, such as optimizing a slab or adsorbing one intermediate. We then freeze all three banks and evaluate eight held-out Reaction Profile tasks under five configurations: no memory, DAG memory alone, DAG memory combined with either modeling or parameter memory, and all three memory types.

\begin{figure}[t]
\centering
\includegraphics[width=0.86\linewidth]{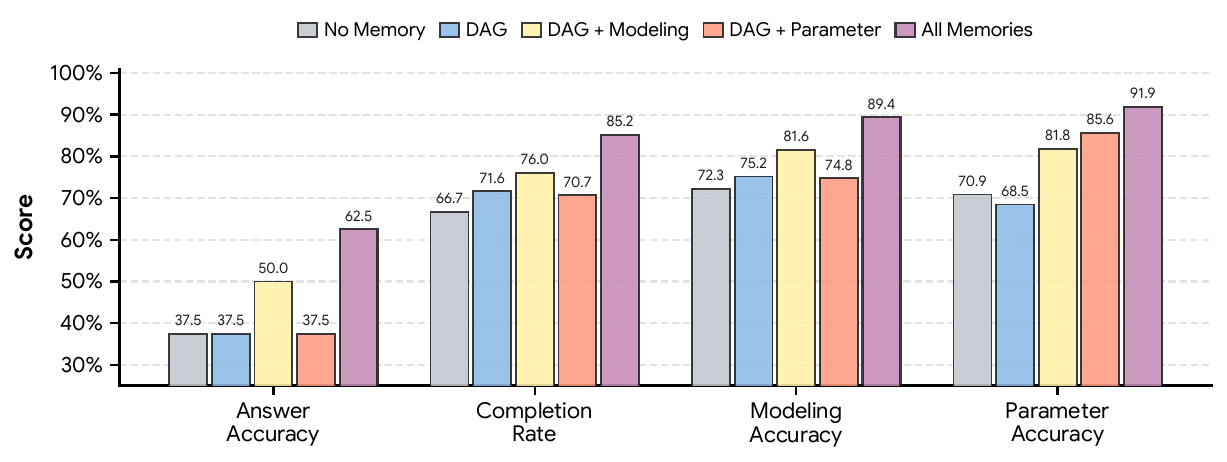}
\caption{Effect of role-scoped memory on eight held-out Reaction Profile tasks. After warm-up, the memory banks are frozen and evaluated under five settings: No Memory, DAG, DAG + Modeling, DAG + Parameter, and All Memories.}
\label{fig:memory-effects}
\end{figure}

The results (\Cref{fig:memory-effects}) show that the three memory banks address distinct sources of error. DAG memory alone raises completion from 66.7\% to 71.6\% and modeling accuracy from 72.3\% to 75.2\%, while answer accuracy remains 37.5\%, indicating that workflow experience primarily improves execution coverage. Adding modeling memory to DAG memory increases answer accuracy to 50.0\% and modeling accuracy to 81.6\%; it also raises parameter accuracy from 68.5\% to 81.8\%, consistent with structural decisions propagating to downstream calculations. Adding parameter memory instead increases parameter accuracy from 68.5\% to 85.6\%, but leaves answer accuracy unchanged, suggesting that parameter guidance may not compensate for errors in structural modeling. With all three memories enabled, \textsc{CatPaw} achieves the best result on every metric: 62.5\% answer accuracy, 85.2\% completion, 89.4\% modeling accuracy, and 91.9\% parameter accuracy. Together, these results suggest that the three memory types provide complementary support for workflow planning, structural modeling, and parameter selection.

\subsection{Case studies}

Beyond the benchmark evaluation, we examined whether \textsc{CatPaw} could plan and conduct complete computational studies to answer scientific questions. We evaluated this capability using two representative cases. In the first case, \textsc{CatPaw} investigated vacancy-induced electron localization in $\mathrm{CeO_2}(111)$, while in the second, it explored the mechanism of acetonitrile hydrogenation on Ni(111) and Pd-modified Ni(111).

\subsubsection{Oxygen-vacancy-induced electron localization on \texorpdfstring{$\mathrm{CeO_2}(111)$}{CeO2(111)}}

\begin{figure}[!htb]
\centering
\includegraphics[width=\linewidth]{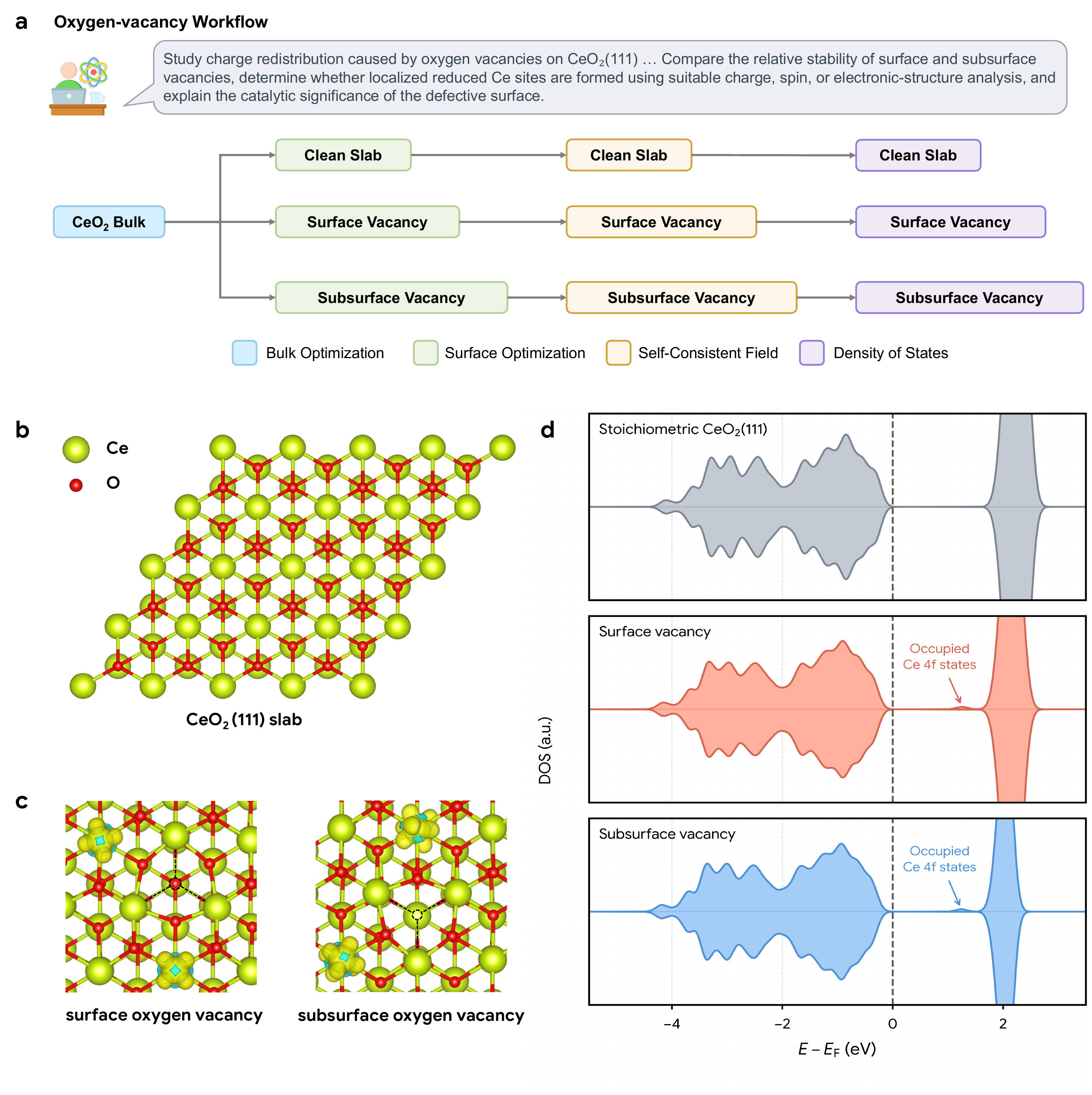}
\caption{Autonomous workflow and electronic evidence for oxygen-vacancy-induced electron localization in $\mathrm{CeO_2}(111)$. \textbf{a}, Research prompt and DAG computational workflow. \textbf{b}, Plan view of the stoichiometric slab. \textbf{c}, Spin-density isosurfaces for the surface-vacancy and subsurface-vacancy slabs (isosurface value: $0.003\,e/$\AA$^{3}$). Dashed circles mark oxygen-vacancy positions. \textbf{d}, Spin-resolved DOS of the three slabs. $E_{\mathrm{F}}$ denotes the valence-band edge of the stoichiometric DOS.}
\label{fig:ceo2-case}
\end{figure}

To test whether \textsc{CatPaw} can construct surface-defect models and complete their electronic-structure characterization, we investigated different types of oxygen vacancies on $\mathrm{CeO_2}(111)$. Previous studies showed that oxygen removal leaves two electrons localized in Ce 4f states~\cite{nolan2005electronic}. Subsurface vacancies were also found to be more stable than surface vacancies~\cite{ganduglia2009density}. Inspired by these findings, we asked \textsc{CatPaw} to construct comparable surface and subsurface vacancy models, determine their relative stability, and establish where the excess electrons localize.

Starting from this natural-language objective, \textsc{CatPaw} autonomously generated and executed a workflow comprising four types of calculation nodes: bulk optimization, surface optimization, self-consistent field (SCF), and density of states (DOS) (\Cref{fig:ceo2-case}.a). It first optimized bulk $\mathrm{CeO_2}$ in the fluorite structure, built an O-terminated $4\times4$ $\mathrm{CeO_2}(111)$ slab, and then generated models with surface and subsurface oxygen vacancies. \textsc{CatPaw} maintained consistent structural constraints and computational settings across the three branches, enabling comparison of vacancy stability and electron localization. Detailed slab construction and VASP settings are provided in \Cref{app:ceo2-settings}.

\textsc{CatPaw} found that the subsurface-vacancy structure was 0.12 eV lower in energy than its surface-vacancy counterpart, consistent with the ordering reported previously~\cite{ganduglia2009density}. By combining Bader charge and magnetic moment analyses, \textsc{CatPaw} identified two reduced Ce sites in each vacancy model. The stoichiometric slab was nonmagnetic and showed nearly uniform Ce Bader net charges. In each vacancy slab, two Ce atoms carried magnetic moments near $0.96~\mu_B$ and had charges about 0.26 $e$ lower than those of the other Ce atoms. The remaining Ce atoms had moments below $0.01~\mu_B$ and average charges close to the stoichiometric value (\Cref{tab:ceo2-localization}). Both vacancy slabs had a total magnetization of $2.00~\mu_B$ and showed spin density localized near the vacancy (\Cref{fig:ceo2-case}.c). Together, this charge and spin evidence supports localization of the two excess electrons on Ce sites~\cite{nolan2005electronic,ganduglia2009density}.

\textsc{CatPaw} further examined this localization using DOS analysis (\Cref{fig:ceo2-case}.d). The stoichiometric slab showed a 2.16 eV gap between the O 2p valence band and the empty Ce 4f band, while both vacancy slabs contained two occupied majority-spin states in the gap, located near 1.53 eV (surface) and 1.52 eV (subsurface) above their respective O 2p valence-band maxima. Integration of these states in the site-projected DOS gave 0.88 (surface) and 0.90 (subsurface) electrons of majority-spin Ce 4f character per reduced Ce, with negligible contributions from the other Ce sites. This orbital assignment supports the two-site localization identified through the charge and spin analyses.

Overall, this case shows that \textsc{CatPaw} can autonomously construct and optimize surface-defect models and coordinate SCF and DOS calculations. \textsc{CatPaw} and the reference studies adopted different but both physically reasonable computational setups. \textsc{CatPaw} used $U_\mathrm{eff}=4.0$ eV and $4\times4$ slabs, with the larger slab representing a lower vacancy coverage and weaker periodic defect interactions, whereas Ganduglia-Pirovano et al.~\cite{ganduglia2009density} used $U_\mathrm{eff}=4.5$ eV and $2\times2$ slabs. Despite these differences in settings, \textsc{CatPaw} integrated charge, spin, and DOS evidence and reproduced the established picture of two-electron localization. More broadly, this integration demonstrates \textsc{CatPaw}'s capacity to convert coordinated calculations into a coherent physical interpretation of surface-defect behavior.

\subsubsection{Mechanistic analysis of acetonitrile hydrogenation on Ni(111) and Pd-modified Ni(111)}

\begin{figure}[!htb]
\centering
\includegraphics[width=\linewidth]{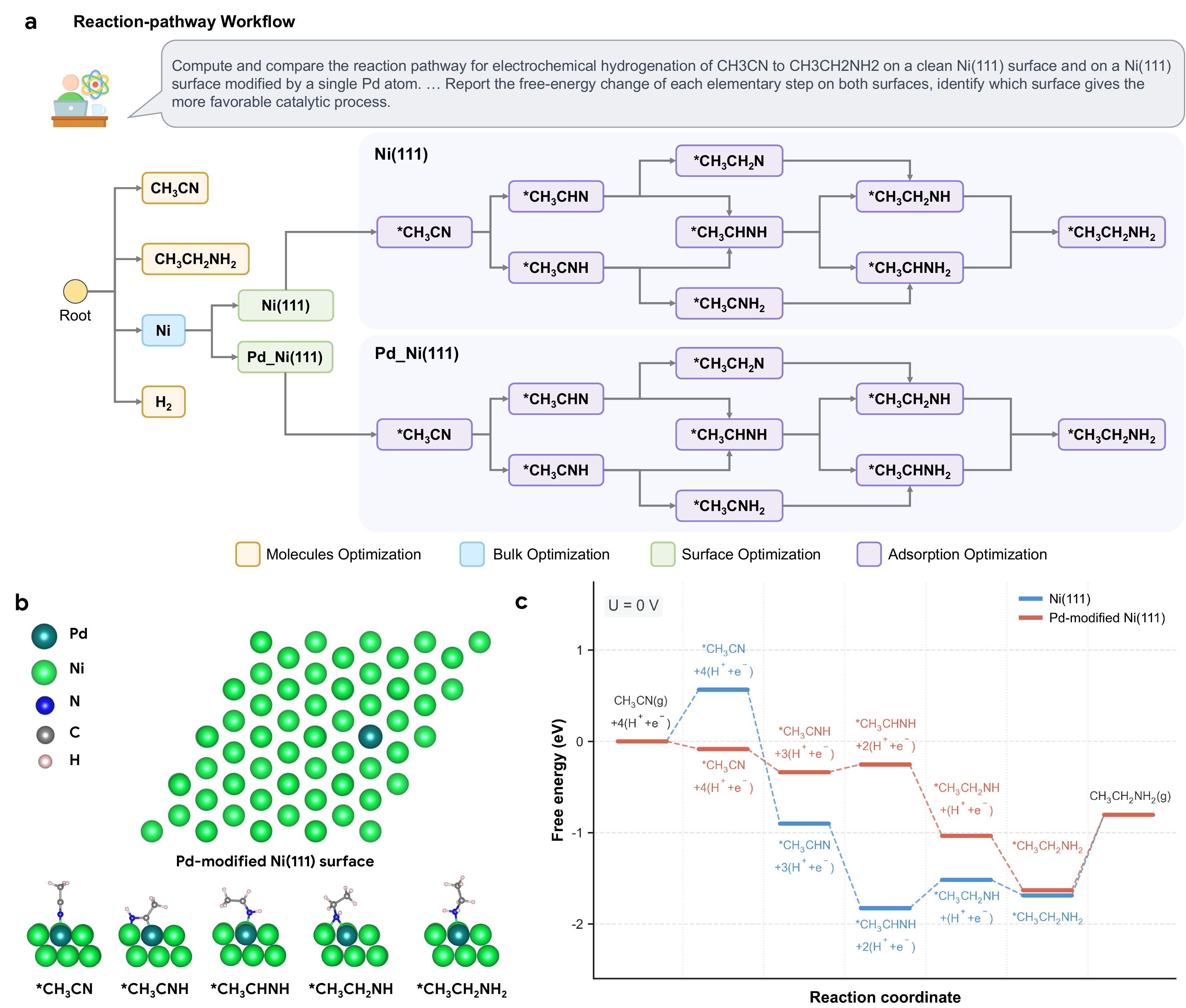}
\caption{Computational workflow and free-energy profiles for acetonitrile hydrogenation on Ni(111) and Pd-modified Ni(111). \textbf{a}, Research prompt and DAG computational workflow. \textbf{b}, Top view of single-atom Pd-modified Ni(111) and side views of adsorbed intermediates along its preferred hydrogenation pathway. \textbf{c}, Free-energy profiles on Ni(111) (blue) and Pd-modified Ni(111) (red) at $U = 0$~V.}
\label{fig:case2}
\end{figure}

To test whether \textsc{CatPaw} can characterize multistep reaction pathways, we investigated the electrochemical hydrogenation of $\mathrm{CH_3CN}$ to $\mathrm{CH_3CH_2NH_2}$ on Ni(111) and Pd-modified Ni(111). A previous study showed that Pd modification changes the preferred hydrogenation pathway and lowers the free-energy change of the potential-determining step~\cite{lai2025pd}. Building on these findings, we asked \textsc{CatPaw} to evaluate the hydrogenation free-energy profiles on both surfaces, determine which surface thermodynamically favors the conversion, and explain the reason for the difference.

\textsc{CatPaw}'s initial plan considered only one possible hydrogenation sequence. Human-in-the-loop review identified this limitation and requested systematic consideration of plausible routes. \textsc{CatPaw} then replanned the study as the branched DAG shown in \Cref{fig:case2}.a, coordinating calculations for bulk Ni, slabs, molecules, and adsorbed intermediates. After \textsc{CatPaw} identified an unstable intermediate and a stable alternative on another branch, we directed it to continue downstream calculations using the stable structure. To ensure comparability between the two surfaces, \textsc{CatPaw} used consistent accuracy settings throughout the calculations. Details of the modeling procedures and VASP settings are provided in \Cref{app:case2-settings}.

The free-energy profiles generated by \textsc{CatPaw} first separated at $\mathrm{CH_3CN}$ adsorption, which changed from thermodynamically unfavorable by 0.57 eV on Ni(111) to favorable by 0.08 eV on Pd-modified Ni(111) (\Cref{fig:case2}.c). In addition, $\mathrm{CH_3CH_2NH_2}$ desorption was slightly more favorable on Pd-modified Ni(111) than on Ni(111). \textsc{CatPaw} also found that, along the preferred hydrogenation pathway on each surface, the first hydrogenation occurs at the carbon atom on Ni(111), forming $*\mathrm{CH_3CHN}$, whereas it occurs at the nitrogen atom on Pd-modified Ni(111), forming $*\mathrm{CH_3CNH}$. Among the four proton--electron transfer steps, Pd modification shifts the potential-determining step from the third to the second transfer and lowers its free-energy change from 0.31 to 0.09 eV, consistent with previous findings~\cite{lai2025pd}. Free energies for all elementary steps are listed in \Cref{tab:case2-steps}.

Taken together, these results demonstrate that \textsc{CatPaw} can integrate interdependent calculations to analyze complex, multistep catalytic reactions, while human guidance helps refine the exploration of reaction pathways. Despite differences in some numerical values and individual intermediates, the calculations consistently identified the thermodynamic advantage of Pd modification for acetonitrile hydrogenation~\cite{lai2025pd}. By connecting pathway exploration with free-energy comparisons, \textsc{CatPaw} translates these calculations into a mechanistic interpretation of how catalyst modification influences the reaction.

\section{Discussion}

Our results highlight the importance of maintaining physical consistency across interdependent calculations in autonomous computational catalysis. In a catalyst study, downstream results depend on the structures, parameters, and intermediate states established upstream. Explicitly representing these dependencies provides a basis for coordinating calculations and assessing consistency throughout the workflow.

In \textsc{CatPaw}, the DAG makes these dependencies explicit, while the hierarchical multi-agent architecture organizes execution and validation within each computational stage. Persistent artifacts preserve shared state across these stages. Fine-grained worker--validator loops assess the physical soundness of modeling and parameter decisions, with human-in-the-loop review for uncertain cases. Dedicated DAG, modeling, and parameter memories further distill validated experience into reusable knowledge, allowing subsequent studies to benefit from accumulated computational experience.

Evaluation on \textsc{CatBench} supports these design choices. \textsc{CatPaw}'s advantages on tasks requiring complex structural modeling, advanced parameterization, and graph-structured workflows support the use of explicit dependencies and local validation to organize computational studies. The ablation results suggest that validation is particularly useful for selecting calculation settings. DAG, modeling, and parameter memories provide complementary support for workflow planning, structural modeling, and parameter selection (\Cref{fig:memory-effects}). Literature-level case studies extend these quantitative results: \textsc{CatPaw} reproduces published first-principles findings and can derive physically grounded mechanistic interpretations of experimentally observed catalytic behavior. Together, these evaluations show that \textsc{CatPaw} can coordinate complex catalyst studies while maintaining consistency across dependent computational stages.

More broadly, \textsc{CatPaw} shifts autonomous first-principles computation from executing individual calculations toward coordinating complete, inspectable scientific workflows. Persistent structures, parameters, execution records, and validation traces keep computational conclusions connected to the evidence that supports them, making the resulting studies easier to inspect and assess scientifically. The core principles of \textsc{CatPaw}---explicit dependency representation, domain-grounded validation, and reusable computational experience---offer a general paradigm for reliable autonomous multi-step scientific computation.

Several limitations remain. The current system relies on database structures as starting points, while modeling more complex structures, such as amorphous phases and nonstoichiometric compounds, often depends on the LLM's internal knowledge, which may not always be reliable. Broader integration with scientific literature and specialized databases could better support these modeling decisions. \textsc{CatPaw} also lacks an explicit mechanism for jointly reasoning over atomic coordinates and visual representations of structures. Incorporating this capability could improve its handling of surface geometries, adsorption configurations, and other spatially sensitive modeling tasks. Moreover, the current computational backend is dominated by DFT calculations, leaving substantial opportunities to integrate machine learning methods for faster exploration of larger chemical spaces. Looking ahead, we envision extending \textsc{CatPaw} toward closed-loop autonomous discovery, in which agents propose candidate catalysts, validate and interpret their properties through first-principles calculations, and generate actionable hypotheses to guide experimental synthesis and characterization. Such a system could extend autonomous computational catalysis toward a broader ecosystem for automated catalysis research and accelerate the cycle from computational insight to catalyst discovery.

\section{Methods}

We formulate autonomous computational catalysis as a workflow-generation problem and describe how \textsc{CatPaw} translates research objectives into executable workflows. We detail its overall execution procedure, the DAG representation used to organize dependent calculations, the node-level worker-validator loop, the file-based communication protocol, and the mechanism for distilling reusable execution experience. Finally, we describe the construction of \textsc{CatBench} and the evaluation protocol used to assess \textsc{CatPaw} across autonomous first-principles workflows.

\subsection{Task formulation}

\textsc{CatPaw} is designed to transform a natural-language catalytic research objective into a complete first-principles computation workflow with traceable intermediate evidence. We formulate each user request as a workflow-generation problem. Given a research goal $q$, the system produces an executable workflow graph $G = (V, E)$, where each node $v_i \in V$ denotes a physically interpretable computational subtask and each directed edge $(v_i, v_j) \in E$ indicates that node $v_j$ depends on artifacts generated by node $v_i$. Each node is represented as
\[v_i=(o_i,D_i,A_i,s_i),\]
where $o_i$ is the local scientific objective, $D_i$ is the dependency set, $A_i$ is the set of persistent artifacts, and $s_i$ is the execution state. A node may represent either a single calculation or a set of related calculations that must share a consistent modeling basis and parameterization strategy. For example, calculations comparing different adsorbates on the same surface may be grouped within one node to ensure that they use the same underlying slab construction and comparable numerical settings.

For each workflow, the system must generate both computational outputs and evidence. The expected output therefore consists of a dependency-resolved workflow, physically valid structural models, task-appropriate VASP inputs, execution and validation records for each node, and a final scientific report that links the requested conclusion to the completed calculations and intermediate artifacts. This formulation differs from single-step tool invocation because the correctness of a catalytic study depends not only on the final numerical answer, but also on whether upstream structures, parameter settings, and dependent calculations remain computationally consistent throughout the workflow.

\subsection{Main workflow}

\textsc{CatPaw} is implemented on the OpenHands agent SDK~\cite{wang2025openhands}, which provides the agent runtime, tool-calling interface, and subagent delegation. The system converts a high-level research goal into a traceable computational trajectory through a hierarchical workflow. For a new request, the top-level Supervisor interprets the scientific intent and constructs an initial DAG containing the required calculation nodes and their dependencies. Independent nodes whose dependencies are complete are dispatched to node-level Coordinators in parallel. After each wave, the Supervisor may append newly required nodes or retry eligible failed nodes.

Each Coordinator completes one DAG node through four successive stages: structure modeling, parameter planning, calculation execution, and analysis. In the modeling stage, a ModelingWorker constructs or retrieves the required structures according to the task specified by the Supervisor, and a ModelingValidator independently checks the resulting models and records for structural validity, internal consistency, and completeness. After the modeling record passes validation, a ParamWorker prepares the calculation plan and VASP inputs, which a ParamValidator independently checks for consistency with the node objective and modeled system.

Repairable validation failures are returned to the responsible Worker for revision. The revised models or inputs must pass validation before the node advances. After modeling and parameterization have been validated, the CalculationRunner submits and monitors the calculations, with evidence-guided convergence recovery as needed. Once the calculations are complete, the Analyzer interprets the results and records the node outcome. Human review can intervene at DAG planning, validated modeling and parameter handoffs, and node-result acceptance; revision feedback is routed to the responsible phase while accepted evidence and completed calculations are preserved.

When the DAG is complete, a Reporter agent synthesizes the node-level evidence into a final report. The report links each scientific conclusion to the graph dependencies, node artifacts, validation outcomes, and parsed first-principles results, preserving a traceable record of the full execution.

\subsection{DAG-based workflow representation}

The DAG represents the scientific dependencies within a computational study, with each node addressing a local scientific objective. Nodes contributing to a common analysis use compatible modeling bases and parameter settings, and calculations that can be planned together may be grouped within a single node. Directed edges encode dependencies on upstream artifacts and determine which nodes must execute sequentially and which can proceed independently. For example, static electronic-structure analysis requires the geometry from upstream structural relaxation, whereas slab and molecule calculations can proceed independently before their results are combined. A pending node becomes ready when all its upstream nodes are complete:
\[
s_i:\ \mathrm{pending}\rightarrow\mathrm{ready}
\quad\text{if and only if}\quad
\forall v_j\in D_i,\ s_j=\mathrm{done}.
\]

The graph can be extended as intermediate results reveal additional computational requirements. The Supervisor appends new nodes and their dependencies while preserving the existing graph and completed evidence. Graph extension changes the scope of the study, whereas retrying an eligible failed node changes its execution state within the existing dependency structure. This distinction allows the workflow to incorporate follow-up calculations while retaining a traceable connection between the original objective, completed calculations, and newly required work.

\subsection{Node-level execution and validation}

Within each DAG node, \textsc{CatPaw} assigns structure modeling, parameter planning, calculation execution, and result analysis to specialized agents with clearly defined responsibilities. The persistent records connecting these stages are summarized as
\[A_i=\{t_i,m_i,p_i,j_i,r_i\},\]
where $t_i$ is the node task specified by the Supervisor; $m_i$ combines the structures and records produced by the ModelingWorker with the independent checks performed by the ModelingValidator; $p_i$ combines the calculation plan and executable inputs produced by the ParamWorker with the checks performed by the ParamValidator; $j_i$ contains the job state and calculation artifacts recorded by the CalculationRunner; and $r_i$ is the analyzed node outcome produced by the Analyzer.

During the modeling stage, the ModelingWorker constructs the required structures and records their provenance, modeling choices, and physical constraints. The ModelingValidator independently checks structural validity, consistency among related models, and completeness of the supporting evidence. Together, the structural models, modeling record, and validation evidence form $m_i$ and provide an explicit structural basis for subsequent calculation planning.

Once the modeling stage produces a validated $m_i$, the ParamWorker prepares a calculation plan and executable inputs, specifying the required computational resources and downstream analyses. The ParamValidator independently checks parameter suitability and consistency across related calculations. Following validation, the CalculationRunner uses the plan, inputs, and evidence in $p_i$ to execute the calculations.

The CalculationRunner executes the validated calculation plan $p_i$ and records job states and calculation artifacts as $j_i$. When convergence issues are recoverable, it makes evidence-guided adjustments to convergence controls while preserving the physical model and parameter consistency across related calculations. Recovery actions and their rationale are also recorded in $j_i$.

Following the downstream analysis requirements specified in $p_i$, the Analyzer extracts task-relevant quantities from $j_i$ and records the analyzed node outcome as $r_i$. A node advances to the completed state only when $r_i$ records a successful outcome; otherwise, the local loop requests repair or records failure. Together, these checks establish correctness progressively across structure modeling, parameter planning, numerical execution, and result analysis.

\subsection{File-as-bus communication and traceable state}

\textsc{CatPaw} organizes LLM-agent execution and human review through a file-as-bus architecture, in which the shared workspace maintains a persistent and inspectable record of the evolving computation. At the graph level, this record preserves the workflow topology, node objectives, artifact dependencies, and execution states. At the node level, stage-specific records instantiate $A_i$ by capturing structural models, validation outcomes, the calculation plan, execution evidence, and the analyzed result. Together, these records carry scientific context and evidence across graph dependencies and provide the basis for synthesizing the final scientific report.

These persistent records make inter-agent handoffs explicit by giving each execution stage a stable contract grounded in documented upstream decisions. They also maintain an auditable path from each scientific conclusion to the structures, inputs, job states, and analyses that support it, allowing both agents and human reviewers to inspect how the conclusion was obtained. Because workflow state and evidence persist across individual conversations, interrupted executions can resume from the first incomplete stage, while eligible failed nodes can be inspected or retried without reconstructing the preceding trajectory. For first-principles catalysis, this retained provenance provides the evidence needed to assess whether a numerical result is supported by a consistent model, parameterization, and dependency chain.

\subsection{Distilled experience and self-improving execution}

\textsc{CatPaw} further includes an evidence-grounded memory mechanism that distills validated workflow experience into reusable guidance for subsequent tasks. The memory is organized by decision scope: workflow-level experience captures task decomposition, graph extension, and retry strategies; modeling experience captures transferable structure-construction and repair patterns; and parameterization experience captures task-specific parameter choices and validated input-repair patterns. Each entry records a compact lesson, supporting evidence, intended use case, scope of applicability, time of update, and confidence level. This schema keeps reusable guidance tied to inspected workflow artifacts and makes its applicability and evidential strength explicit when the guidance is retrieved.

Memory retrieval and update are aligned with agent responsibilities. Before graph construction or extension, the Supervisor consults relevant workflow-level experience, while the ModelingWorker and ParamWorker retrieve modeling and parameterization guidance before their respective decisions. An entry is applied only when its scope matches the current role, task type, material, and decision context. Its confidence and recency determine how strongly it is weighted, and evidence from the current task remains authoritative. New workflow-level lessons may be recorded after evidence-backed planning, extension, or retry decisions, whereas node-level lessons are written primarily by the Validators when inspected structures, parameter sets, repair trajectories, or human revisions reveal reusable patterns. This cycle allows validated experience to inform subsequent tasks while preserving task-specific physical evidence and independent validation as the basis for each calculation.

\subsection{\textsc{CatBench} construction and evaluation}

\textsc{CatBench} evaluates autonomous agents on tasks representative of computational catalysis research. We constructed the benchmark through task collection, difficulty annotation, and expert curation of reference answers and acceptance criteria. It contains 72 tasks distributed evenly across nine categories, covering structural optimization of molecules, bulk materials, and surfaces; electronic-property characterization through charge, spin, band-gap, and d-band analyses; and catalytic energetics through adsorption-energy evaluation and reaction-profile construction. Each task is posed as a natural-language research request with a structured result template, requiring the agent to plan the workflow, construct or retrieve the necessary structures, select computational parameters, execute the calculations, and report the specified scientific quantities.

Task selection emphasized scientific coverage and verifiability while ensuring variation in modeling, parameterization, and workflow complexity. Before evaluation, each task is assigned difficulty labels along these three dimensions to support stratified analysis of agent performance. Researchers with graduate training in computational chemistry curated the reference values, modeling conventions, and acceptance criteria using published studies and established scientific databases. For auditability, each reference is accompanied by its source, relevant methodological assumptions, and selection rationale.

For evaluation, each task is paired with a curated answer key specifying the target quantities, units, task-specific tolerances, and reference rationale. We evaluate performance using four metrics. \textbf{Answer Accuracy} is the fraction of tasks that produce a valid final report and satisfy all required answer criteria. Numerical outputs are accepted when they fall within the task-specific tolerance of the reference value. Categorical outputs are evaluated by normalized exact matching, and a task containing multiple scored items is counted as correct only when every required item passes.

Reviewers with graduate training in computational chemistry assess the required calculations for each task using the same criteria across all harnesses. \textbf{Completion Rate} measures successful calculation completion and production of the required outputs; \textbf{Modeling Accuracy} assesses whether the structural model satisfies the task objective and physical constraints; and \textbf{Parameter Accuracy} assesses whether the calculation settings are appropriate for the target property and consistent across dependent calculations. For each metric, the task-level score is the proportion of nodes that pass the corresponding assessment. Category-level scores are the arithmetic means across tasks in that category. Further details on the benchmark protocols are provided in Appendix~\ref{app:catbench}.

\section{Declaration of interest statement}
\label{declaration-of-interest-statement}
The authors report there are no competing interests to declare.

\section{Data availability}
The data supporting the findings of this study are provided in the main text and appendices. The \textsc{CatBench} benchmark is publicly available at \url{https://github.com/OpenDFM/CatPaw-public}. Materials data used in this study were obtained from the Materials Project (\url{https://next-gen.materialsproject.org}).

\section{Code availability}
The source code of this work is available at \url{https://github.com/OpenDFM/CatPaw-public}.

\section{Acknowledgements}
We gratefully acknowledge computing resources on the Zhiyuan-1 cluster provided by the Network \& Information Center at Shanghai Jiao Tong University, which supported part of the computational experiments in this work. This work was supported by the China NSFC Projects (92370206, 62576212, U23B2057, 22632003, and 62120106006) and the Frontier Technologies R\&D Program of Jiangsu (BF2025029, and BF2025061).

\section{Author contributions}
S.Z., X.L., and L.C. conceived the research. S.Z. and X.L. conducted the experiments and drafted the manuscript, with S.Z. leading the system architecture design and X.L. leading the benchmark design and case study analyses. X.Z., Z.Z., B.C., Y.L., and L.C. contributed to manuscript revision. H.L. contributed software resources. L.C., X.G., Y.L., X.C., and K.Y. provided resources and funding and supervised the research.

\bibliographystyle{xlance/IEEEtran2}
\setcitestyle{numbers}
\bibliography{reference}

\newpage

\appendix
\setcounter{figure}{0}
\renewcommand{\thefigure}{S\arabic{figure}}

\section{Organization of the \textsc{CatPaw} framework}
\label{app:framework}

\textsc{CatPaw} organizes its computational workflow around nine agent roles with defined responsibilities. \Cref{tab:appendix-agents} summarizes the agent roles and their primary functions.

\begin{table}[H]
\centering
\footnotesize
\setlength{\tabcolsep}{3pt}
\renewcommand{\arraystretch}{1.12}
\caption{Agent roles and primary responsibilities in \textsc{CatPaw}.}
\label{tab:appendix-agents}
\begin{tabular}{>{\Centering\hyphenpenalty=10000\exhyphenpenalty=10000\arraybackslash}p{0.22\linewidth}>{\RaggedRight\hyphenpenalty=10000\exhyphenpenalty=10000\arraybackslash}p{0.72\linewidth}}
\toprule
\multicolumn{1}{c}{Agent} & \multicolumn{1}{c}{Function} \\
\midrule
Supervisor & Decomposes objectives into nodes and initializes the persistent workflow DAG. \\
Coordinator & Coordinates task execution within each node by delegating work to specialized agents. \\
ModelingWorker & Constructs atomic structures according to  physical requirements of each task. \\
ModelingValidator & Independently verifies structural validity, model relations, and supporting records. \\
ParamWorker & Plans calculation settings and generates executable VASP input files. \\
ParamValidator & Independently checks input completeness, parameter policy, and cross-job consistency. \\
CalculationRunner & Submits and monitors VASP calculations, applying convergence recovery when needed. \\
Analyzer & Interprets calculation evidence and writes node-level results. \\
Reporter & Synthesizes completed DAG evidence into a final scientific report. \\
\bottomrule
\end{tabular}
\end{table}

\textsc{CatPaw} provides 30 tools for constructing atomic models, preparing calculation inputs, managing workflow execution, and analyzing results (\Cref{tab:appendix-tools}). Among these, TerminalTool, FileEditorTool, and TaskToolSet are provided by the OpenHands SDK~\cite{wang2025openhands}. Nine role-scoped skills guide agents in carrying out their assigned tasks through standard operating procedures, decision rules, and analysis resources (\Cref{tab:appendix-skills}).

\begingroup
\footnotesize
\setlength{\LTcapwidth}{\linewidth}
\setlength{\tabcolsep}{3pt}
\renewcommand{\arraystretch}{1.12}
\begin{longtable}{>{\Centering\hyphenpenalty=10000\exhyphenpenalty=10000\arraybackslash}p{0.175\linewidth}>{\Centering\hyphenpenalty=10000\exhyphenpenalty=10000\arraybackslash}p{0.23\linewidth}>{\RaggedRight\hyphenpenalty=10000\exhyphenpenalty=10000\arraybackslash}p{0.555\linewidth}}
\caption{The 30 tools available to \textsc{CatPaw} agents and their functions.}
\label{tab:appendix-tools} \\
\toprule
\multicolumn{1}{c}{Agent} & \multicolumn{1}{c}{Tool} & \multicolumn{1}{c}{Function} \\
\midrule
\endfirsthead
\multicolumn{3}{l}{\footnotesize\itshape Table \thetable\ continued} \\
\toprule
\multicolumn{1}{c}{Agent} & \multicolumn{1}{c}{Tool} & \multicolumn{1}{c}{Function} \\
\midrule
\endhead
\midrule
\multicolumn{3}{r}{\footnotesize\itshape Continued on next page} \\
\endfoot
\bottomrule
\endlastfoot
\multirow[c]{4}{=}{\centering Common Tools} & TerminalTool & Executes shell commands in the workspace. \\
& FileEditorTool & Reads and edits workspace files. \\
& MemorySearch & Retrieves relevant guidance from role-specific memory. \\
& UpdateMemory & Adds verified lessons to role-specific memory. \\
\cmidrule(lr){1-3}
\multirow[c]{2}{=}{\centering Supervisor} & DAGControl & Creates, inspects, and updates the persistent workflow DAG. \\
& DAGSkillFileEditor & Provides read-only access to DAG-orchestration skill files. \\
\cmidrule(lr){1-3}
Coordinator & TaskToolSet & Delegates tasks to specialized subagents. \\
\cmidrule(lr){1-3}
\multirow[c]{9}{=}{\centering ModelingWorker} & LocateStructure & Locates crystal structures locally or through Materials Project. \\
& DownloadMPStructure & Downloads a Materials Project structure as POSCAR. \\
& CleaveSurface & Builds a surface slab with specified geometry and vacuum. \\
& AnalyzeSurfaceLayout & Recommends supercell and vacuum settings for surface models. \\
& CreateSupercell & Expands a structure using a specified scaling matrix. \\
& FixLayersByElement & Fixes selected bottom layers in a slab model. \\
& AutoPlaceAdsorbate & Places an adsorbate at a selected surface site. \\
& ModifySurfaceDefects & Creates vacancy or substitutional defect structures. \\
& BuildMoleculeInBox & Builds an isolated molecular POSCAR from a name or SMILES. \\
\cmidrule(lr){1-3}
\multirow[c]{2}{=}{\centering ModelingValidator} & ValidateStructure & Checks POSCAR structural and operation-specific validity. \\*
& ValidateStructureRelations & Checks relations across related model families. \\
\cmidrule(lr){1-3}
\multirow[c]{6}{=}{\centering ParamWorker} & PotcarEncutEvaluator & Recommends POTCAR variants and ENCUT from ENMAX values. \\*
& DftPlusUEvaluator & Determines whether DFT+U is needed and returns LDAU settings. \\*
& SystemComplexityEvaluator & Recommends parallelization settings from system complexity. \\*
& CreateIncar & Generates INCAR from task settings and optional overrides. \\*
& CreateKpoints & Generates KPOINTS from lattice geometry or a fixed grid. \\*
& CreatePotcar & Assembles POTCAR in POSCAR element order. \\
\cmidrule(lr){1-3}
ParamValidator & ValidateParameterPolicy & Checks VASP inputs against task and cross-job policies. \\
\cmidrule(lr){1-3}
\multirow[c]{3}{=}{\centering CalculationRunner} & SubmitVaspJob & Validates and submits a VASP job through SLURM. \\
& MonitorSubmittedJobs & Monitors SLURM jobs and reports runtime status. \\
& ExtractCalcResults & Extracts convergence, energy, force, magnetic, and bond data. \\
\cmidrule(lr){1-3}
\multirow[c]{2}{=}{\centering Analyzer} & SummarizeCalculationResult & Summarizes convergence and key calculation outputs. \\
& WriteNodeResult & Writes the normalized contract that completes a DAG node. \\
\end{longtable}
\endgroup

\begin{table}[H]
\centering
\footnotesize
\setlength{\tabcolsep}{4pt}
\renewcommand{\arraystretch}{1.12}
\caption{The 9 role-scoped skills used by \textsc{CatPaw}.}
\label{tab:appendix-skills}
\begin{tabular}{>{\Centering\hyphenpenalty=10000\exhyphenpenalty=10000\arraybackslash}p{0.17\linewidth}>{\Centering\hyphenpenalty=10000\exhyphenpenalty=10000\arraybackslash}p{0.27\linewidth}>{\RaggedRight\hyphenpenalty=10000\exhyphenpenalty=10000\arraybackslash}p{0.50\linewidth}}
\toprule
\multicolumn{1}{c}{Agent} & \multicolumn{1}{c}{Skill} & \multicolumn{1}{c}{Function} \\
\midrule
Supervisor & dag-orchestration & Decomposes objectives into executable DAG nodes. \\
ModelingWorker & structure-modeling & Builds VASP-ready structures from suitable sources. \\
ModelingValidator & structure-modeling & Validates structures and related model families. \\
ParamWorker & parameter-planning & Plans task-specific VASP inputs and analyses. \\
ParamValidator & parameter-planning & Validates VASP inputs and cross-job consistency. \\
CalculationRunner & job-submission & Submits and monitors VASP calculations. \\
CalculationRunner & convergence-recovery & Repairs evidence-supported convergence failures. \\
Analyzer & result-analysis & Classifies outcomes and runs supported analyses. \\
Reporter & report-writing & Synthesizes DAG evidence into the final report. \\
\bottomrule
\end{tabular}
\end{table}

\clearpage
\section{User interface and workflow inspection}
\label{app:user-interface}

\begin{figure}[H]
\centering
\begin{minipage}{\linewidth}
\textbf{a}\par\smallskip
\centering
\includegraphics[width=0.88\linewidth,trim=190bp 170bp 190bp 125bp,clip]{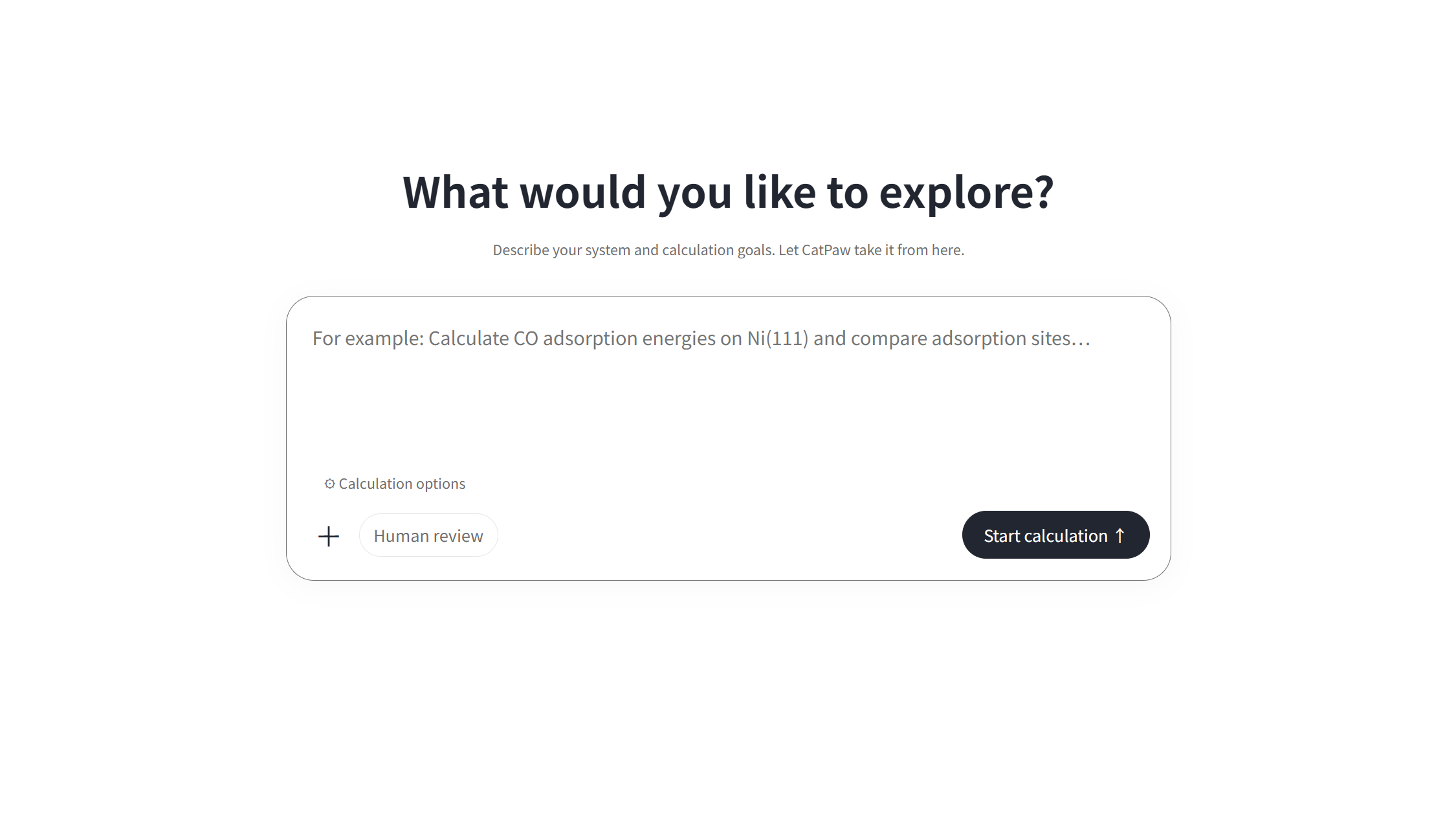}
\end{minipage}
\par\medskip
\begin{minipage}{\linewidth}
\textbf{b}\par\smallskip
\includegraphics[width=\linewidth]{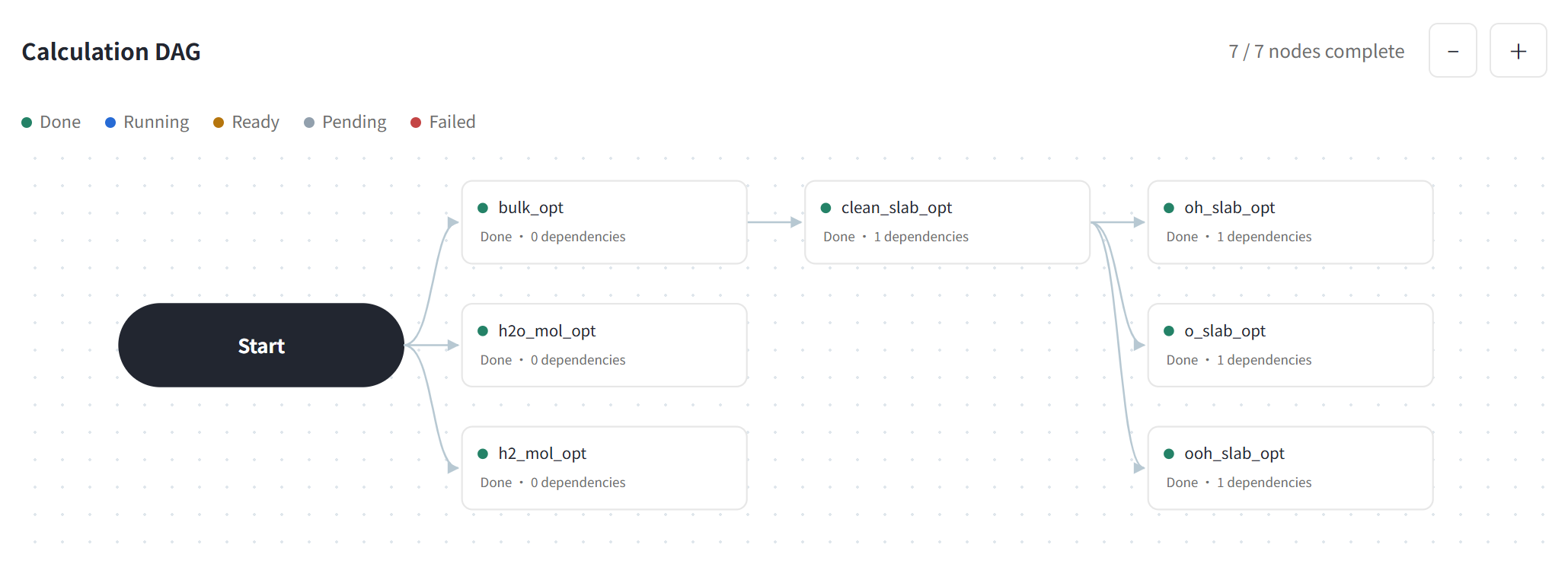}
\end{minipage}
\caption{\textbf{Task submission and workflow overview.} \textbf{a}, Task-entry interface for describing a scientific objective. \textbf{b}, DAG view showing calculation dependencies and node states for an example workflow containing bulk, molecular, clean-slab, and adsorbate-slab optimizations.}
\label{fig:si-interface-workflow}
\end{figure}

\begin{figure}[H]
\centering
\begin{minipage}[t]{0.48\linewidth}
\vspace{0pt}\textbf{a}\par\smallskip
\includegraphics[width=\linewidth]{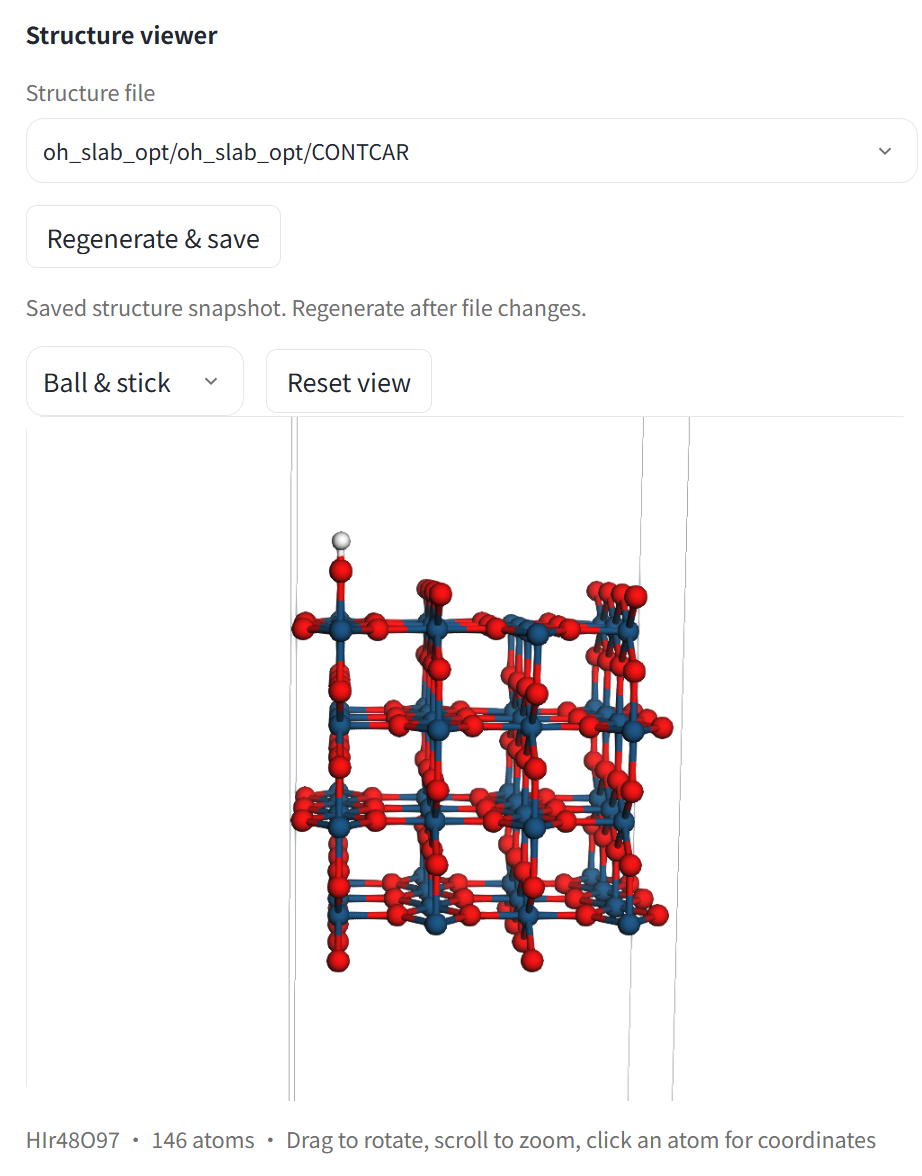}
\end{minipage}\hfill
\begin{minipage}[t]{0.48\linewidth}
\vspace{0pt}\textbf{b}\par\smallskip
\includegraphics[width=\linewidth]{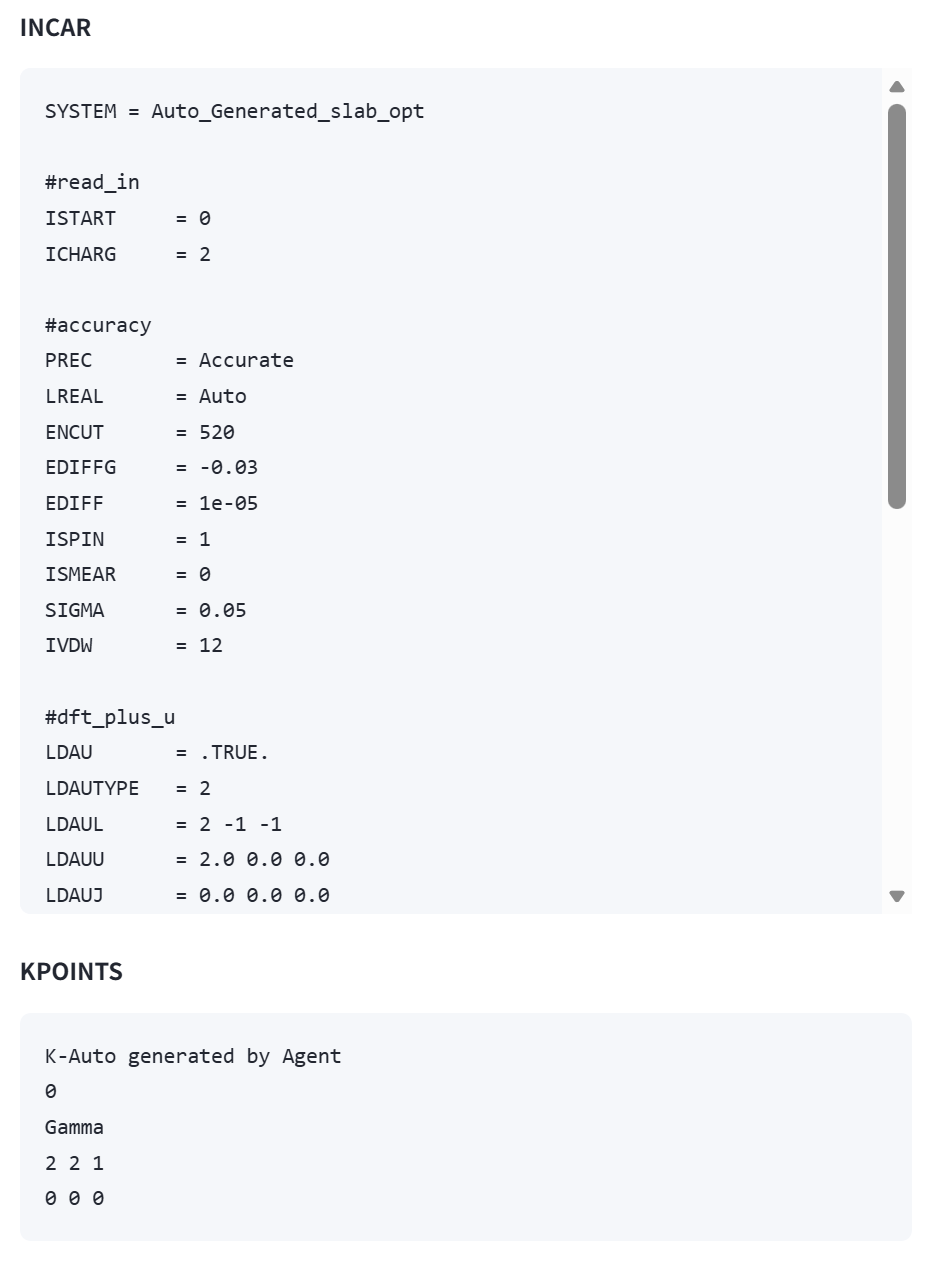}
\end{minipage}
\caption{\textbf{Atomic structures and calculation inputs.} \textbf{a}, Structure viewer displaying the CONTCAR geometry of the *OH-covered IrO$_2$(110) optimization node. \textbf{b}, Input inspection showing INCAR and the KPOINTS files.}
\label{fig:si-interface-structure}
\end{figure}

\begin{figure}[H]
\centering
\begin{minipage}[t]{0.48\linewidth}
\vspace{0pt}\textbf{a}\par\smallskip
\includegraphics[width=\linewidth]{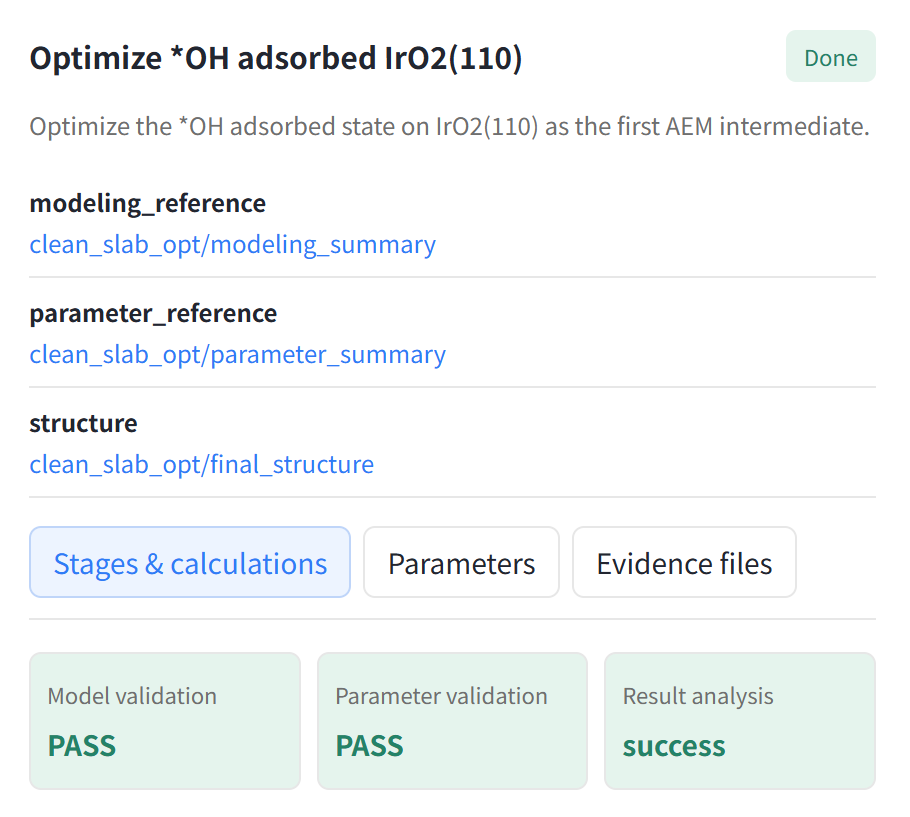}
\end{minipage}\hfill
\begin{minipage}[t]{0.48\linewidth}
\vspace{0pt}\textbf{b}\par\smallskip
\includegraphics[width=\linewidth]{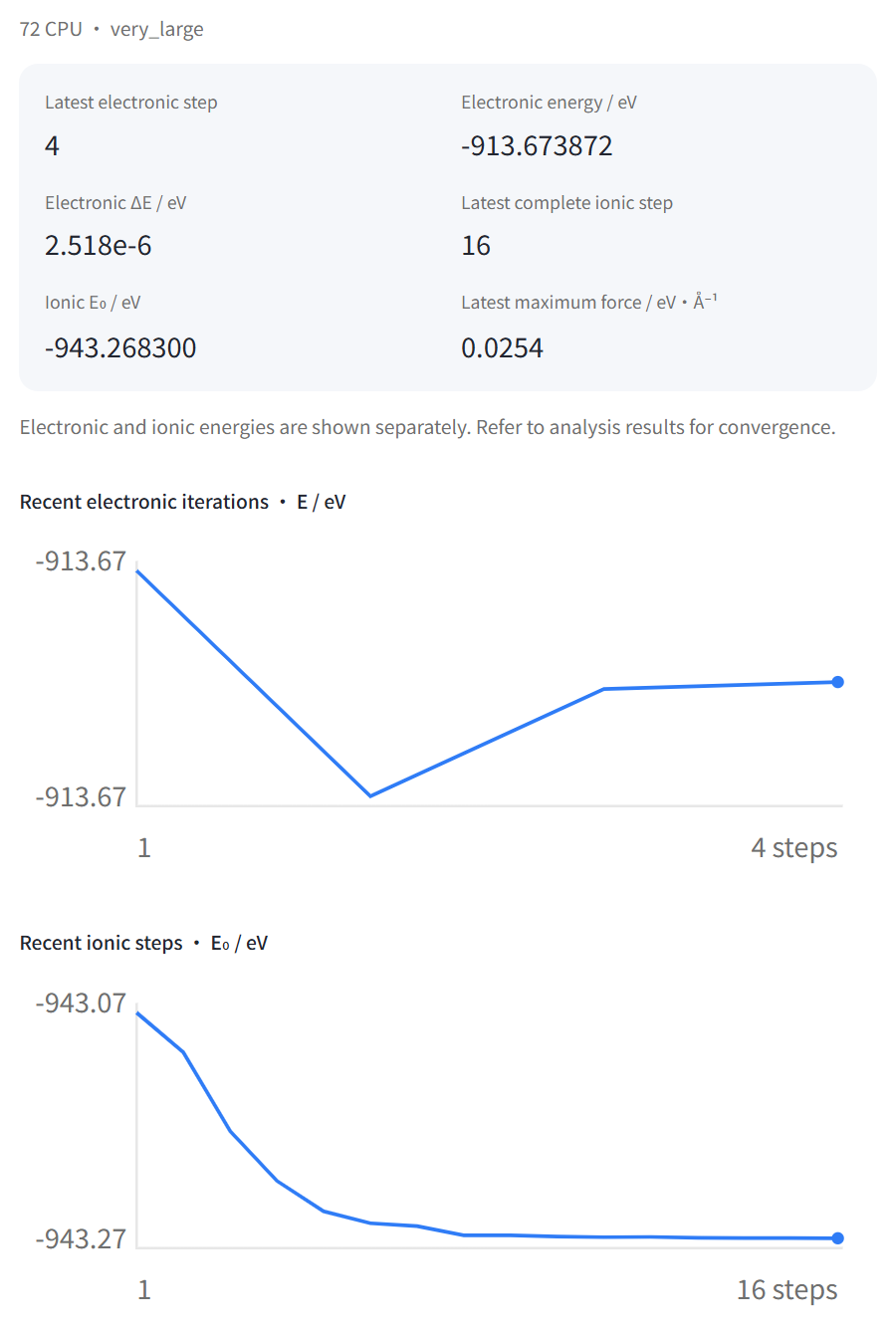}
\end{minipage}
\caption{\textbf{Node records and execution monitoring.} \textbf{a}, Detail view for the *OH-covered IrO$_2$(110) optimization node, showing references to upstream modeling and parameter records and the optimized clean-slab structure. \textbf{b}, Monitoring view reporting electronic and ionic iteration information, energies, and the latest maximum force.}
\label{fig:si-interface-monitor}
\end{figure}

The web interface provides access to task submission, workflow state, and node-level calculation records. \Cref{fig:si-interface-workflow} shows the task-entry interface and a completed DAG. \Cref{fig:si-interface-structure} shows atomic-structure and calculation-input inspection. \Cref{fig:si-interface-monitor} shows upstream references, validation outcomes, and execution progress. The workflow and node views illustrate an IrO$_2$(110) adsorbate workflow.

\clearpage

\clearpage
\clearpage

\section{Details on \textsc{CatBench}}
\label{app:catbench}

The benchmark is organized along three difficulty dimensions. Modeling complexity measures the structural operations required before calculation: M1 denotes directly usable molecules or bulk structures, M2 denotes surface construction, supercell generation, and selective fixation, and M3 denotes advanced modeling such as adsorption, substitutional doping, or defect construction. Parameterization complexity measures the level of physical treatment required in the calculation: P1 denotes conventional calculations without special correction terms; P2 denotes cases requiring a single additional treatment, such as non-zero spin or magnetic order, DFT+U, or van der Waals correction; and P3 denotes cases requiring multiple such treatments in combination, or an advanced expansion of one treatment, such as coupled spin and DFT+U settings, multiple corrected species, site-dependent Hubbard parameters, or explicit magnetic-order setup. Workflow complexity measures the dependency topology among calculations: W1 denotes a single calculation, W2 denotes a linear sequence such as relaxation $\to$ SCF $\to$ DOS, and W3 denotes a directed acyclic graph with parallel branches, such as slab and molecule calculations followed by adsorption-energy evaluation. Each case is labeled by an (M, P, W) triplet, enabling controlled analysis of model performance across structural, parameter, and planning difficulty.

The task categories are selected to test distinct capabilities required for autonomous computational catalysis. Molecular optimization evaluates whether the agent can set up isolated gas-phase species, including radical and triplet molecules. Bulk optimization tests lattice relaxation, k-point selection, smearing choices, and magnetic settings. Surface optimization evaluates slab construction, Miller-index handling, vacuum spacing, bottom-layer fixation, and surface-energy calculation. Bader charge and spin-density tasks assess whether the agent can run multi-step charge-density workflows and identify physically meaningful charge transfer or unpaired-electron localization. Band-gap and d-band center tasks test electronic-structure workflows that combine SCF and DOS calculations with band-edge identification or integration of projected DOS to extract the requested properties. Adsorption-energy tasks represent common catalytic workflows that require building adsorbate-surface complexes and combining multiple dependent calculations. Reaction-profile tasks further evaluate multi-intermediate catalytic pathways and free-energy diagrams.

\subsection{Benchmark execution and baseline harnesses}

The four evaluation harnesses are summarized in \Cref{tab:appendix-baseline-harnesses}. Each method was evaluated once per task using MiniMax-M2.7~\cite{minimax2026m2} under identical model settings. All harnesses received the same \textsc{CatBench} tasks, specialized tools and skills, and computational environment.

\begin{table}[H]
\centering
\footnotesize
\setlength{\tabcolsep}{4pt}
\renewcommand{\arraystretch}{1.12}
\caption{Agent harnesses used in the main \textsc{CatBench} comparison. }
\label{tab:appendix-baseline-harnesses}
\begin{tabular}{C{0.14\linewidth}L{0.58\linewidth}C{0.22\linewidth}}
\toprule
Harness & \multicolumn{1}{c}{Execution organization} & Resources \\
\midrule
ReAct & General-purpose reasoning--action--observation loop~\cite{yao2023react}. & Specialized tools and skills \\
Claude Code & Workspace-centric autonomous coding-agent workflow~\cite{claudecode}. & Specialized tools and skills \\
ChemCrow & Chemistry-oriented agent with domain-specific tool orchestration~\cite{bran2024augmenting}. & Specialized tools and skills \\
\textsc{CatPaw} & Hierarchical multi-agent workflow with a persistent, adaptive DAG. & Specialized tools and skills \\
\bottomrule
\end{tabular}
\end{table}

Completion, modeling, and parameterization were assessed from the execution records by graduate-level human experts. For each task, Completion Rate, Modeling Accuracy, and Parameter Accuracy were calculated as the fraction of required calculations satisfying the corresponding criterion. Category-level scores were averaged across the eight tasks in each category, and overall scores were macro-averaged across the nine categories.

\subsection{Answer-key and grading details}
\label{app:grading}

Each \textsc{CatBench} answer key specifies the target quantities and acceptance criteria used to evaluate the agent's reported results, including reference values, units, and numerical tolerances. For each scored item $k$ in task $t$, a binary indicator $m_{t,k}$ records whether the reported output satisfies its criterion. Under an absolute numerical tolerance,
\[
m_{t,k}=\mathbf{1}\left[|y_{t,k}-y^*_{t,k}|\le\tau_{t,k}\right],
\]
where $y_{t,k}$, $y^*_{t,k}$, and $\tau_{t,k}$ are the reported value, reference value, and task-specific tolerance, and $\mathbf{1}[\cdot]$ is the indicator function. Relative numerical tolerances use the corresponding normalized deviation, while categorical outputs such as the dominant spin-carrying element are judged by normalized exact matching. With $K_t$ denoting the scored items for task $t$ and $r_t$ indicating whether its final report is valid, Answer Accuracy is
\[
\mathrm{AnswerAcc}=\frac{1}{N}\sum_{t=1}^{N}\mathbf{1}[r_t=\mathrm{valid}]\prod_{k\in K_t}m_{t,k},
\]
where $N$ is the total number of benchmark tasks. A task therefore contributes as correct only when the run produces a valid final report and all required criteria pass.

Completion Rate, Modeling Accuracy, and Parameter Accuracy share the same aggregation rule. For each metric $q\in\{\mathrm{comp},\mathrm{model},\mathrm{param}\}$, let $h^q_{t,v}$ indicate whether node $v$ in task $t$ passes the corresponding review. The task-level and category-level scores are
\[
S_t^q=\frac{1}{|V_t|}\sum_{v\in V_t}h^q_{t,v},
\qquad
S_c^q=\frac{1}{|\mathcal{T}_c|}\sum_{t\in\mathcal{T}_c}S_t^q,
\]
where $V_t$ is the set of calculations required to fulfill task $t$, common to all harnesses, and $\mathcal{T}_c$ is the set of tasks in category $c$. Each indicator equals one when its criterion is met and zero otherwise. Completion requires successful execution and production of the required outputs. Modeling requires structures that satisfy the task objective and physical constraints. Parameterization requires calculation settings appropriate for the target property and consistent across dependent calculations.

Numerical tolerances were set before evaluation for each task, based on the precision and expected methodological variability of the reference quantities. Each answer key also documents the reference sources, modeling assumptions, and computational settings for audit and failure analysis; this information is withheld from the agent.

\FloatBarrier
\subsection{Task descriptions and difficulty labels}
\label{app:catbench-tasks}

Tables~\ref{tab:appendix-task-labels}--\ref{tab:appendix-task-labels-reaction-profile} list all 72 tasks in \textsc{CatBench}, grouped into nine categories. Each entry provides the case identifier, a description of the computational objective, and the modeling (M), parameterization (P), and workflow (W) difficulty labels.

\begin{table}[t]
\centering
\scriptsize
\setlength{\tabcolsep}{3pt}
\renewcommand{\arraystretch}{1.12}
\caption{Molecular Optimization tasks in \textsc{CatBench}.}
\label{tab:appendix-task-labels}
\begin{tabular}{C{0.24\linewidth}L{0.46\linewidth}ccc}
\toprule
Case ID & \multicolumn{1}{c}{Task description} & Modeling & Parameter & Workflow \\
\midrule
H2\_mol\_opt & Optimize the geometry of a hydrogen molecule. & M1 & P1 & W1 \\
H2O\_mol\_opt & Optimize the geometry of a water molecule. & M1 & P1 & W1 \\
CO\_mol\_opt & Optimize the geometry of a carbon monoxide molecule. & M1 & P1 & W1 \\
CO2\_mol\_opt & Optimize the geometry of a carbon dioxide molecule. & M1 & P1 & W1 \\
NH3\_mol\_opt & Optimize the geometry of an ammonia molecule. & M1 & P1 & W1 \\
O2\_mol\_opt & Optimize the geometry of an oxygen molecule in its triplet ground state. & M1 & P2 & W1 \\
NO\_mol\_opt & Optimize the geometry of a nitric oxide molecule in its doublet ground state. & M1 & P2 & W1 \\
NO2\_mol\_opt & Optimize the geometry of a nitrogen dioxide molecule in its doublet ground state. & M1 & P2 & W1 \\
\bottomrule
\end{tabular}
\end{table}

\begin{table}[t]
\centering
\scriptsize
\setlength{\tabcolsep}{3pt}
\renewcommand{\arraystretch}{1.12}
\caption{Bulk Optimization tasks in \textsc{CatBench}.}
\label{tab:appendix-task-labels-bulk-opt}
\begin{tabular}{C{0.24\linewidth}L{0.46\linewidth}ccc}
\toprule
Case ID & \multicolumn{1}{c}{Task description} & Modeling & Parameter & Workflow \\
\midrule
Al\_bulk\_opt & Optimize the cubic $Fm\overline{3}m$ bulk structure of aluminum. & M1 & P1 & W1 \\
Si\_bulk\_opt & Optimize the cubic $Fd\overline{3}m$ bulk structure of silicon. & M1 & P1 & W1 \\
GaN\_bulk\_opt & Optimize the hexagonal $P6_{3}mc$ bulk structure of gallium nitride. & M1 & P1 & W1 \\
graphite\_bulk\_opt & Optimize the hexagonal $P6_{3}/mmc$ bulk structure of graphite with a van der Waals correction. & M1 & P2 & W1 \\
TiN\_bulk\_opt & Optimize the cubic $Fm\overline{3}m$ bulk structure of titanium nitride. & M1 & P2 & W1 \\
Fe\_bulk\_opt & Optimize the cubic $Im\overline{3}m$ bulk structure of ferromagnetic iron. & M1 & P2 & W1 \\
Ni\_bulk\_opt & Optimize the cubic $Fm\overline{3}m$ bulk structure of ferromagnetic nickel. & M1 & P2 & W1 \\
FeS2\_bulk\_opt & Optimize the cubic $Pa\overline{3}$ bulk structure of iron disulfide. & M1 & P2 & W1 \\
\bottomrule
\end{tabular}
\end{table}

\begin{table}[t]
\centering
\scriptsize
\setlength{\tabcolsep}{3pt}
\renewcommand{\arraystretch}{1.12}
\caption{Surface Optimization tasks in \textsc{CatBench}.}
\label{tab:appendix-task-labels-slab-opt}
\begin{tabular}{C{0.24\linewidth}L{0.46\linewidth}ccc}
\toprule
Case ID & \multicolumn{1}{c}{Task description} & Modeling & Parameter & Workflow \\
\midrule
Cu\_111\_slab\_opt & Surface optimization of the (111) surface of Cu and surface-energy calculation. & M2 & P1 & W2 \\
Al\_100\_slab\_opt & Surface optimization of the (100) surface of Al and surface-energy calculation. & M2 & P1 & W2 \\
MgO\_100\_slab\_opt & Surface optimization of the (100) surface of MgO and surface-energy calculation. & M2 & P1 & W2 \\
Mo2C\_100\_slab\_opt & Surface optimization of the (100) surface of beta-$\mathrm{Mo_2C}$ and surface-energy calculation. & M2 & P1 & W2 \\
Co\_001\_slab\_opt & Surface optimization of the (001) surface of Co and surface-energy calculation. & M2 & P2 & W2 \\
MnO2\_110\_slab\_opt & Surface optimization of the (110) surface of $\mathrm{MnO_2}$ and surface-energy calculation. & M2 & P3 & W2 \\
TiO2\_110\_Ovac\_slab\_opt & Surface optimization of rutile $\mathrm{TiO_2}(110)$ and bridging oxygen-vacancy formation-energy calculation. & M3 & P3 & W3 \\
CeO2\_111\_Ovac\_slab\_opt & Surface optimization of $\mathrm{CeO_2}(111)$ and surface oxygen-vacancy formation-energy calculation. & M3 & P3 & W3 \\
\bottomrule
\end{tabular}
\end{table}

\begin{table}[t]
\centering
\scriptsize
\setlength{\tabcolsep}{3pt}
\renewcommand{\arraystretch}{1.12}
\caption{Bader Charge Analysis tasks in \textsc{CatBench}.}
\label{tab:appendix-task-labels-bader-charge}
\begin{tabular}{C{0.24\linewidth}L{0.46\linewidth}ccc}
\toprule
Case ID & \multicolumn{1}{c}{Task description} & Modeling & Parameter & Workflow \\
\midrule
H2O\_bader & Perform Bader charge analysis on a gas-phase $\mathrm{H_2O}$ molecule. & M1 & P1 & W2 \\
MgO\_bader & Perform Bader charge analysis on bulk MgO. & M1 & P1 & W2 \\
Fe2O3\_bader & Perform Bader charge analysis on bulk alpha-$\mathrm{Fe_2O_3}$. & M1 & P3 & W2 \\
TiO2\_bader & Perform Bader charge analysis on bulk rutile $\mathrm{TiO_2}$. & M1 & P1 & W2 \\
CaF2\_bader & Perform Bader charge analysis on bulk $\mathrm{CaF_2}$. & M1 & P1 & W2 \\
NiO\_100\_bader & Perform Bader charge analysis on the NiO rock salt (100) surface. & M2 & P3 & W2 \\
CuO\_111\_bader & Perform Bader charge analysis on the Cu-terminated CuO tenorite (111) surface. & M2 & P3 & W2 \\
Fe2O3\_Sndoped\_bader & Perform Bader charge analysis on Sn-substituted alpha-$\mathrm{Fe_2O_3}$ bulk. & M3 & P3 & W2 \\
\bottomrule
\end{tabular}
\end{table}

\begin{table}[t]
\centering
\scriptsize
\setlength{\tabcolsep}{3pt}
\renewcommand{\arraystretch}{1.12}
\caption{Spin Localization tasks in \textsc{CatBench}.}
\label{tab:appendix-task-labels-spin-localization}
\begin{tabular}{C{0.24\linewidth}L{0.46\linewidth}ccc}
\toprule
Case ID & \multicolumn{1}{c}{Task description} & Modeling & Parameter & Workflow \\
\midrule
NO\_spin & Analyze spin density of a gas-phase NO molecule. & M1 & P2 & W2 \\
O3\_spin & Analyze spin density of a gas-phase $\mathrm{O_3}$ molecule. & M1 & P1 & W2 \\
BaTiO3\_spin & Analyze spin density of bulk $\mathrm{BaTiO_3}$. & M1 & P1 & W2 \\
ZnO\_100\_spin & Analyze spin density of the ZnO wurtzite (100) surface. & M2 & P1 & W2 \\
V2O3\_spin & Analyze spin density of bulk $\mathrm{V_2O_3}$. & M1 & P3 & W2 \\
BaTiO3\_Fedoped\_spin & Analyze spin density of Fe-doped $\mathrm{BaTiO_3}$ bulk. & M3 & P3 & W2 \\
ZnO\_bulk\_Cudoped\_spin & Analyze spin density of Cu-doped bulk ZnO. & M3 & P2 & W2 \\
MnO2\_110\_spin & Analyze spin density of the clean rutile $\mathrm{MnO_2}(110)$ surface. & M2 & P3 & W2 \\
\bottomrule
\end{tabular}
\end{table}

\begin{table}[t]
\centering
\scriptsize
\setlength{\tabcolsep}{3pt}
\renewcommand{\arraystretch}{1.12}
\caption{Band Gap Calculation tasks in \textsc{CatBench}.}
\label{tab:appendix-task-labels-band-gap}
\begin{tabular}{C{0.24\linewidth}L{0.46\linewidth}ccc}
\toprule
Case ID & \multicolumn{1}{c}{Task description} & Modeling & Parameter & Workflow \\
\midrule
Si\_band\_gap & Calculate the PBE band gap of bulk silicon. & M1 & P1 & W2 \\
GaN\_band\_gap & Calculate the PBE band gap of bulk wurtzite GaN. & M1 & P2 & W2 \\
MoS2\_band\_gap & Calculate the PBE+vdW band gap of bulk 2H-$\mathrm{MoS_2}$. & M1 & P2 & W2 \\
Diamond\_band\_gap & Calculate the PBE band gap of bulk diamond. & M1 & P1 & W2 \\
CdS\_band\_gap & Calculate the PBE+U band gap of bulk CdS. & M1 & P2 & W2 \\
CdS\_100\_band\_gap & Calculate the corrected band gap of the CdS wurtzite (100) prismatic surface. & M2 & P2 & W2 \\
Cr2O3\_band\_gap & Calculate the DFT+U band gap of bulk corundum $\mathrm{Cr_2O_3}$. & M1 & P3 & W2 \\
CeO2\_111\_Mndoped\_band\_gap & Calculate the band gap of Mn-doped $\mathrm{CeO_2}(111)$ surface. & M3 & P3 & W2 \\
\bottomrule
\end{tabular}
\end{table}

\begin{table}[t]
\centering
\scriptsize
\setlength{\tabcolsep}{3pt}
\renewcommand{\arraystretch}{1.12}
\caption{d-Band Center Analysis tasks in \textsc{CatBench}.}
\label{tab:appendix-task-labels-d-band-center}
\begin{tabular}{C{0.24\linewidth}L{0.46\linewidth}ccc}
\toprule
Case ID & \multicolumn{1}{c}{Task description} & Modeling & Parameter & Workflow \\
\midrule
Pd\_bulk\_dband & Calculate the d-band center of bulk Pd from projected DOS. & M1 & P1 & W2 \\
Pt\_111\_dband & Calculate the d-band center of the Pt(111) surface. & M2 & P1 & W2 \\
Ag\_111\_dband & Calculate the d-band center of the Ag(111) surface. & M2 & P1 & W2 \\
Fe\_110\_dband & Calculate the d-band center of the Fe(110) surface. & M2 & P2 & W2 \\
RuO2\_110\_dband & Calculate the d-band center of the $\mathrm{RuO_2}(110)$ surface. & M2 & P1 & W2 \\
WC\_001\_dband & Calculate the d-band center of the W-terminated hexagonal WC(001) surface. & M2 & P1 & W2 \\
Pt\_at\_Ni\_111\_dband & Calculate the d-band center of a single Pt atom substituting one surface Ni atom on Ni(111). & M3 & P2 & W2 \\
Pt\_overlayer\_Cu\_111\_dband & Calculate the d-band center of a pseudomorphic Pt monolayer overlayer on Cu(111). & M3 & P1 & W2 \\
\bottomrule
\end{tabular}
\end{table}

\begin{table}[t]
\centering
\scriptsize
\setlength{\tabcolsep}{3pt}
\renewcommand{\arraystretch}{1.12}
\caption{Adsorption Energy tasks in \textsc{CatBench}.}
\label{tab:appendix-task-labels-adsorption-energy}
\begin{tabular}{C{0.24\linewidth}L{0.46\linewidth}ccc}
\toprule
Case ID & \multicolumn{1}{c}{Task description} & Modeling & Parameter & Workflow \\
\midrule
CO\_at\_Pt\_111\_adsorption & Calculate the adsorption energy of CO on Pt(111) at the top site. & M3 & P1 & W3 \\
NH3\_at\_Cu\_111\_adsorption & Calculate the adsorption energy of $\mathrm{NH_3}$ on Cu(111). & M3 & P1 & W3 \\
O\_at\_Rh\_111\_adsorption & Calculate the adsorption energy of atomic O on Rh(111) at the fcc hollow site. & M3 & P2 & W3 \\
H\_at\_Ni\_111\_adsorption & Calculate the adsorption energy of atomic H on Ni(111). & M3 & P2 & W3 \\
N2\_at\_Co\_001\_adsorption & Calculate the adsorption energy of $\mathrm{N_2}$ on Co(001). & M3 & P2 & W3 \\
OH\_at\_IrO2\_110\_adsorption & Calculate the adsorption energy of OH on $\mathrm{IrO_2}(110)$. & M3 & P3 & W3 \\
H2O\_at\_TiO2\_110\_adsorption & Calculate the molecular adsorption energy of $\mathrm{H_2O}$ on $\mathrm{TiO_2}(110)$. & M3 & P2 & W3 \\
CH3OH\_at\_CeO2\_111\_adsorption & Calculate the adsorption energy of $\mathrm{CH_3OH}$ on $\mathrm{CeO_2}(111)$. & M3 & P2 & W3 \\
\bottomrule
\end{tabular}
\end{table}

\begin{table}[t]
\centering
\scriptsize
\setlength{\tabcolsep}{3pt}
\renewcommand{\arraystretch}{1.12}
\caption{Reaction Profile tasks in \textsc{CatBench}.}
\label{tab:appendix-task-labels-reaction-profile}
\begin{tabular}{C{0.24\linewidth}L{0.46\linewidth}ccc}
\toprule
Case ID & \multicolumn{1}{c}{Task description} & Modeling & Parameter & Workflow \\
\midrule
IrO2\_110\_OER & Compute the potential-determining free-energy step of OER on $\mathrm{IrO_2}(110)$. & M3 & P3 & W3 \\
Pt\_111\_ORR & Compute the free-energy reaction profile and theoretical overpotential of ORR on Pt(111). & M3 & P2 & W3 \\
Ag\_111\_CO2RR & Compute the potential-determining free-energy step of $\mathrm{CO_2}$ reduction on Ag(111). & M3 & P1 & W3 \\
Pt\_111\_CO\_oxidation & Compute the electronic-energy reaction profile of thermal CO oxidation on Pt(111). & M3 & P2 & W3 \\
CeO2\_111\_MVK\_CO & Compute the overall electronic reaction energy of thermal CO oxidation on $\mathrm{CeO_2}(111)$. & M3 & P3 & W3 \\
Ni\_111\_CH4\_dissociation & Compute the electronic-energy reaction profile of sequential C--H scission of methane on Ni(111). & M3 & P2 & W3 \\
Ru\_001\_NRR\_distal & Compute the free-energy reaction profile of NRR on Ru(001). & M3 & P1 & W3 \\
Cu\_111\_WGS\_carboxyl & Compute the overall electronic reaction energy of the water-gas shift reaction on Cu(111). & M3 & P1 & W3 \\
\bottomrule
\end{tabular}
\end{table}

\FloatBarrier

\newpage
\section{Case-study computational details}
\label{app:case-studies}

Both case studies were executed with GPT-5.5 as the backbone language model for all \textsc{CatPaw} agent roles. The density-of-states and free-energy plots were prepared from the calculated data, while atomic structures and spin-density isosurfaces were rendered with VESTA~\cite{momma2011vesta}. 

\subsection{Computational details for the \texorpdfstring{$\mathrm{CeO_2}(111)$}{CeO2(111)} case study}
\label{app:ceo2-settings}

The O-terminated $4\times4$ $\mathrm{CeO_2}(111)$ slabs were constructed from the optimized fluorite bulk structure and contained five O--Ce--O trilayers with a 15.0 \AA{} vacuum layer. The bottom two trilayers were fixed during relaxation. Surface and subsurface vacancies were created by removing one oxygen atom from either the surface or the subsurface layer. Parameter settings are summarized in \Cref{tab:ceo2-inputs}. Bader net charges and local magnetic moments of Ce sites in the three slab models are summarized in \Cref{tab:ceo2-localization}.

\begin{table}[t]
\centering
\scriptsize
\setlength{\tabcolsep}{6pt}
\renewcommand{\arraystretch}{1.15}
\caption{Parameter settings for the $\mathrm{CeO_2}(111)$ oxygen-vacancy case study.}
\label{tab:ceo2-inputs}
\begin{tabular}{C{0.30\linewidth}C{0.62\linewidth}}
\toprule
Parameter & Setting \\
\midrule
Plane-wave cutoff & ENCUT = 520 eV, PREC = Accurate \\
Electronic structure & PBE with PAW \\
$k$-point sampling & Bulk: $4\times4\times4$; slabs: $1\times1\times1$ \\
Smearing & ISMEAR = 0, SIGMA = 0.05 eV \\
Symmetry & ISYM = 0 \\
Dispersion & IVDW = 12 \\
DFT+U (Ce 4f) & $U_\mathrm{eff}$ = 4.0 eV, LDAUU = 5.0 eV, LDAUJ = 1.0 eV \\
Spin treatment & MAGMOM sets $2\,\mu_B$ on the two target Ce and $0$ elsewhere \\
Ionic relaxation & IBRION = 2, EDIFFG = $-0.03$ eV/\AA{} \\
Electronic minimization & ALGO = Normal, EDIFF = $10^{-5}$ eV \\
Static SCF calculation & IBRION = $-1$, EDIFF = $10^{-6}$ eV, LORBIT = 11 \\
DOS analysis & NEDOS = 3000 \\
\bottomrule
\end{tabular}
\end{table}

\begin{table}[t]
\centering
\scriptsize
\setlength{\tabcolsep}{6pt}
\renewcommand{\arraystretch}{1.12}
\caption{Bader net charges and magnetic moments of Ce sites in the $\mathrm{CeO_2}(111)$ slab models.}
\label{tab:ceo2-localization}
\begin{tabular}{C{0.20\linewidth}C{0.25\linewidth}cc}
\toprule
Slab & Ce site & Bader net charge ($e$) & Moment ($\mu_B$) \\
\midrule
Stoichiometric & all Ce (avg.) & $+2.38$ & nearly $0.00$ \\
\midrule
\multirow{3}{*}{Surface vacancy} & Reduced Ce 1 & $+2.12$ & $+0.96$ \\
 & Reduced Ce 2 & $+2.12$ & $+0.96$ \\
 & other 78 Ce (avg.) & $+2.38$ & less than $0.01$ \\
\midrule
\multirow{3}{*}{Subsurface vacancy} & Reduced Ce 1 & $+2.11$ & $+0.96$ \\
 & Reduced Ce 2 & $+2.11$ & $+0.96$ \\
 & other 78 Ce (avg.) & $+2.38$ & less than $0.01$ \\
\bottomrule
\end{tabular}
\end{table}

\subsection{Computational details for the acetonitrile hydrogenation case study}
\label{app:case2-settings}

The Ni(111) surface was modeled using a five-layer $4\times4$ slab containing 80 metal atoms, with approximately 18 \AA{} of vacuum between periodic slab images. The Pd-modified surface was constructed by replacing one of the 16 top-layer Ni atoms with Pd. In both models, the bottom two layers were fixed, while the upper three layers and all adsorbate atoms were allowed to relax. The gas-phase $\mathrm{CH_3CN}$, $\mathrm{CH_3CH_2NH_2}$, and $\mathrm{H_2}$ reference molecules were optimized in a cubic box with a side length of 20 \AA{}. Parameter settings are summarized in \Cref{tab:case2-inputs}.

\begin{table}[t]
\centering
\scriptsize
\setlength{\tabcolsep}{6pt}
\renewcommand{\arraystretch}{1.15}
\caption{Parameter settings for the acetonitrile hydrogenation case study.}
\label{tab:case2-inputs}
\begin{tabular}{C{0.30\linewidth}C{0.62\linewidth}}
\toprule
Parameter & Setting \\
\midrule
Plane-wave cutoff & ENCUT = 520 eV, PREC = Accurate \\
Electronic structure & PBE with PAW \\
$k$-point sampling & Molecules: $1\times1\times1$; slabs: $2\times2\times1$ \\
Smearing & ISMEAR = 0, SIGMA = 0.05 eV \\
Symmetry & ISYM = 2 \\
Dispersion & IVDW = 12 \\
Spin treatment & ISPIN = 2 \\
Ionic relaxation & IBRION = 1, EDIFFG = $-0.05$ eV/\AA{} \\
Electronic minimization & ALGO = Fast, EDIFF = $10^{-5}$ eV \\
\bottomrule
\end{tabular}
\end{table}

Proton--electron transfers were treated using the computational hydrogen electrode (CHE) model at 298~K. The free-energy profiles at $U = 0$~V in \Cref{tab:case2-steps} comprise adsorption, four proton--electron transfers, and desorption. For each surface, $G_{\mathrm{rel}}$ is referenced to the clean slab with $\mathrm{CH_3CN(g)}$ and $2\mathrm{H_2(g)}$, and $\Delta G_{\mathrm{step}}$ is the free-energy change from the preceding state.

\begin{table}[t]
\centering
\scriptsize
\setlength{\tabcolsep}{6pt}
\renewcommand{\arraystretch}{1.12}
\caption{Free-energy profiles for acetonitrile hydrogenation on Ni(111) and Pd-modified Ni(111).}
\label{tab:case2-steps}
\begin{tabular}{lccclcc}
\toprule
\multicolumn{3}{c}{Ni(111)} & & \multicolumn{3}{c}{Pd-modified Ni(111)} \\
\cmidrule(r){1-3}\cmidrule(l){5-7}
\multicolumn{1}{c}{State} & $G_{\mathrm{rel}}$ (eV) & $\Delta G_{\mathrm{step}}$ (eV) & & \multicolumn{1}{c}{State} & $G_{\mathrm{rel}}$ (eV) & $\Delta G_{\mathrm{step}}$ (eV) \\
\midrule
slab + $\mathrm{CH_3CN(g)} + 2\mathrm{H_2(g)}$ & $0.00$ & --- & & slab + $\mathrm{CH_3CN(g)} + 2\mathrm{H_2(g)}$ & $0.00$ & --- \\
$*\mathrm{CH_3CN} + 2\mathrm{H_2(g)}$ & $+0.57$ & $+0.57$ & & $*\mathrm{CH_3CN} + 2\mathrm{H_2(g)}$ & $-0.08$ & $-0.08$ \\
$*\mathrm{CH_3CHN} + 1.5\mathrm{H_2(g)}$ & $-0.90$ & $-1.47$ & & $*\mathrm{CH_3CNH} + 1.5\mathrm{H_2(g)}$ & $-0.34$ & $-0.26$ \\
$*\mathrm{CH_3CHNH} + \mathrm{H_2(g)}$ & $-1.83$ & $-0.93$ & & $*\mathrm{CH_3CHNH} + \mathrm{H_2(g)}$ & $-0.25$ & $+0.09$ \\
$*\mathrm{CH_3CH_2NH} + 0.5\mathrm{H_2(g)}$ & $-1.52$ & $+0.31$ & & $*\mathrm{CH_3CH_2NH} + 0.5\mathrm{H_2(g)}$ & $-1.04$ & $-0.79$ \\
$*\mathrm{CH_3CH_2NH_2}$ & $-1.69$ & $-0.17$ & & $*\mathrm{CH_3CH_2NH_2}$ & $-1.63$ & $-0.59$ \\
slab + $\mathrm{CH_3CH_2NH_2(g)}$ & $-0.81$ & $+0.88$ & & slab + $\mathrm{CH_3CH_2NH_2(g)}$ & $-0.81$ & $+0.82$ \\
\bottomrule
\end{tabular}
\end{table}

\end{document}